# Starling: Real-Time Venue Crowd Forecasting with Gradient-Boosted Trees and Live Readings

Jayden Bansal

Flock Social LLC, Pennsylvania, USA

social@flockcorp.com

## Abstract

Can an AI model tell how busy a venue is right now? Google Maps shows popular times, a venue’s usual level for each hour, which misses tonight’s crowd. I built Starling, the Flock app’s model, from gradient-boosted trees. It starts from each venue’s usual week and learns how far each hour departs from it, using weather, events, calendars and the venue; the November version also reads the venue’s recent readings, a commercial provider’s relative estimates from 0 to 100. On spring readings from three cities it never trained on, Starling 2.6.0 cut the usual week’s average error by 6.5%. **In November, Starling 2.8.0 reached 96.2% accuracy on the provider-data benchmark**: within 10 points of the provider’s reading over 712,165 venue-hours, against 86.9% for the app’s earlier rule (an hour-old reading when available, else the adjusted weekly pattern), on labels an audit later linked to the provider’s own forecast. Earlier real readings show what live data adds. Replayed on 119,939 readings from 1,754 venues (9 September to 8 October; curves stored on 8 October), the app’s September correction named the right crowd level, out of five, 54.9% of the time (77.0% with an hour-old reading), against 30.2% for the usual week alone and 53.2% for repeating the latest reading. On public counts from seven countries, adding the latest gap from the usual pattern gave the lowest one-hour error in 14 of 15 datasets. Crowd apps can benchmark next-hour forecasts against the preceding hour’s reading.

## 1 Introduction

### 1.1 Background and motivation

A group deciding where to go tonight would like to know whether each option will be busy when they arrive. Consumer maps usually answer with the popular-times chart, which shows the venue’s typical level for each hour of each weekday, averaged over past weeks, sometimes with a coarse live indicator. I call this weekly pattern, lightly smoothed (Section 4.1), the venue’s curve. Möhring et al. studied Google’s chart as a behavioural signal [11]. The curve makes a strong first guess, but it cannot see rain on a particular evening, a game two blocks away, a holiday or the week a place became popular.

I built Flock, an app for planning nights out with friends. Its crowd card shows one integer from 0 to 100, the served number, and one of five crowd levels: *Quiet*, *Not Busy*, *Steady*, *Busy* and *Packed*. The number is relative and does not count people; 100 is the busiest that venue gets. This paper measures how much that number can improve on popular times, and where the improvement comes from. Since 1 November the number has come from Starling, a gradient-boosted tree model that corrects the curve from more than 100 inputs (Section 5).

### 1.2 Research question

Can an AI model tell how busy a venue is right now? More precisely, can a venue’s recent live readings, and gradient-boosted trees that read them with its weather, events and calendar, improve its busyness forecast beyond its typical weekly pattern? This paper measures the improvement on the venues and hours served by a working app. A companion paper [17] evaluates a thermal people counter running on a single core of a Raspberry Pi. No such sensor has counted a venue that has a curve, so no independent count checks this paper’s provider-estimated labels (Section 7.4).

### 1.3 Hypotheses

H1 and H3 concern the live readings and H2 the gradient-boosted trees; H4 to H6 (Section 7.2) test the November retrain, trees that take live readings as inputs. H1 to H3 were written after the findings of Section 3 and several of the Section 6 analyses (Appendix A), so they give the analysis its structure rather than testing predictions made in advance; Section 7.2 holds the first test with rules fixed beforehand.

- **H1.** Using the venue’s own recent live readings to correct its curve reduces error against held-out live readings, on both the five-level scale and the 0 to 100 scale.
- **H2.** A model that predicts how an hour departs from the curve, using context such as weather, events and calendars but no recent history, beats the curve on cities left out of its training.
- **H3.** The value of a live reading decays within hours, so the weight it deserves falls with its age.

### 1.4 A year of work

The forecast grew with the app over a year, from Flock’s start in December 2025 to the November retrain: a rule engine on 1 March 2026, a collector and the first gradient-boosted trees in March, an audited rebuild that went live as v2.6.0-starling on 18 August, a correction built on live readings from 26 September, the model again making the number from 1 November, and the November retrain, 2.8.0, which 3.0.0, trained without the readings a label audit found suspect, replaced on 28 November (Section 7.2). Section 4.7 tells the story in full, and Figure 6 draws it.

### 1.5 Contributions

The main results are the November retrain’s 96.2% accuracy on the provider-data benchmark, read with the audit of its labels, the gain the venue’s own live readings bring over popular times, and the gradient-boosted trees’ gain on the spring rows of cities they never trained on. Rule (b), the comparator below, is the app’s earlier rule: the hour-old reading, or if there is none, the curve plus the venue’s offset (Section 4.5). The contributions are:

- A November retrain, 2.8.0, with 96.2% accuracy on the provider-data benchmark (within 10 points of the provider’s reading, over 712,165 held-out readings) against 86.9% for rule (b). It passed all eight tests of a gate whose hypotheses, split rule and thresholds were fixed before its test data existed. A label audit then found strong evidence that those labels were generated from the provider’s own forecast, so the score measures agreement with the provider’s labels rather than observed crowds and is reported as a provider-data benchmark, with its registered decision (Section 7.2).
- A serving path, in production from 26 September to 13 October 2026, that corrects the venue’s curve with an offset (its recent median gap from the curve) and a nowcast (its latest reading, weighted by age), every weight fitted on earlier dates, in a replay using the 8 October curve snapshot. On 119,939 live readings it names the exact level one hourly slot ahead 54.9% of the time, against 30.8% for the gradient-boosted model it replaced and 30.2% for popular times. It also cuts the popular-times mean absolute error (MAE) by 31.8% on the provider's relative 0 to 100 readings (Section 6.1). Rule (a) repeats the newest reading up to 12 hours old, else popular times, and rule (b) the hour-old reading, else curve plus offset; they score 53.2% and 54.7% exact. Most of the gain over popular times came on rows with an hour-old reading, and a simplified rule built on that finding served from 13 October to 1 November.

- Starling's gradient-boosted decision-tree model of the departure from the curve (the delta model), which lowered MAE against the curve by 6.5% on the spring rows of three cities it never trained on ($R^2$ +0.040 overall, +0.075 in Miami, +0.040 in Barcelona and –0.003 in Tokyo; Section 6.2), with a complete account of its inputs (Section 5) and four learners compared on the same inputs (Table 12). Those cities are also its validation set, and on the later live readings the spring-trained model lost to the curve (Section 7.3). Its current version, 3.0.0, trained on typical weeks and real live readings and shipped by an explicit override of its gate rule, misses Miami's 9,893 real readings by 25.7 points on average against the curve's 28.4, while landing within 10 and 15 points about as often (27.6% and 38.1%, against 28.4% and 38.5%); Miami had been reused for its selection (Section 7.2.3).
- Three properties of the curves on this provider's readings: the curve is poorly calibrated, with observed busyness rising about half a point for each point of curve; departures from it stay correlated for one to two hours; and within-10 accuracy partly rewards predictions that land on multiples of 5, as the readings do (Section 3).
- An external replication on 5,321,507 hourly records of counts and occupancy estimates in 315 dataset-site series across seven countries (1,787,058 scored hours). Its analysis plan and first amendment were fixed before any count was downloaded; a second amendment, adding the KIT Library, was fixed before that library's data were fetched but after the earlier results were known. On counts the curve is close to calibrated and departures last longer. Under the registered pass rules the hour-old reading beat the curve in 4 of the 15 datasets, and the calibration and decay findings replicated in none. In a comparison without a registered pass rule, adding the latest departure to the next hour's curve gave the lowest one-hour error in 14 of the 15 (Section 6.8).
- Checks built for the November retrain: a gate with an explicit one-point noninferiority margin against the rule served from 13 October to 1 November; tests that training and serving compute identical inputs; a dataset that records where each reading came from; and a retrain test whose split rule and thresholds were committed before its test data existed. The comparator and recipe were chosen later, and 3.0.0 was deployed by a documented exception to the gate (Sections 4 and 7.2).

### 1.6 Outline

Section 2 places this work beside related studies, and Section 3 gives the findings that shaped the design. Sections 4 and 5 describe the data, the evaluation, how Starling was built over the year (4.7) and the model's inputs; Section 6 gives the results, including a replication on public counts. Section 7 interprets them, reports the November retrain and its label audit (7.2), and ends with the limitations; Section 8 concludes. Appendix A lists the choices made after seeing data, and Appendix B the replication's details.

## 2 Related Work

**Point-of-interest visit forecasting.** The closest published task forecasts hourly visits to named points of interest (POIs). BysGNN [7] does this for 400 POIs in each of five US cities using SafeGraph data, whose hourly visits also underlie mobility network models of epidemic spread [3]. It forecasts the next six hours from the previous 24 hours of visits at every venue in a city, a live feed that a consumer app rarely holds. Against a Historical Average baseline (the same weekday over the previous month), which its authors liken to the popular-times chart, its MAE is 40% to 54% lower across the five cities (Houston 8.860 to 4.095 visits); against last week's value at the same hour the gain is 14% to 19% (both computed from its tables). Over the strongest competing graph model its margin is 0.93% to 6.71% across the five cities (4.34% to 6.71% in its main table of three). Its mean absolute percentage error, 60% to 72%, is high, though that measure breaks down near zero [8]. Timokhin et al. [16] estimate hourly venue popularity from venue attributes and compare popular-times data with WiFi counts.

**Occupancy prediction and granularity.** Bollenbach et al. [2] report $R^2$ as high as 0.87 for whole-beach visitor counts one step ahead, but section-level occupancy forecasts one to three days ahead have $R^2$ near zero and often below it (–1.26 to 0.42 across the best models). Following Moore et al. [12], they treat $R^2$ (the share of variation a model captures) above 0.3 as weak, 0.5 as moderate and 0.7 as strong. My task sits at the granularity of a crowd card: one venue, one hour.

**Beating the trivial baseline is not guaranteed.** In a beach-occupancy study [1], a feature-based random forest and a seasonal time-series model (SARIMA) both had higher MAE than naive persistence but lower root mean squared error, which penalises large misses more. In weekly foot-traffic forecasting, a simple weighted average beat an LSTM neural network [9]. For these reasons the served number is scored against persistence of the latest reading, the standard naive benchmark [8], on the same live-reading rows (Sections 4.5 and 6.1). This paper starts from the popular-times curve that a consumer app already holds and measures what a venue's own recent readings add to it. Its label audit (Section 7.2) concerns one of the leakage types in Kapoor and Narayanan's taxonomy [10], a test set not drawn from the distribution of scientific interest: the evidence suggests that the November test labels were generated from the provider's own forecast.

## 3 Preliminary Findings

While designing the correction, I measured the curve against live readings (Section 4.2). Each finding fixed one design decision.

### 3.1 The curve is a poorly calibrated forecast

I matched every verified live reading to its venue's curve value for the same weekday and hour, which gave 9,903 paired rows. A reading's departure from the curve changes sign as the curve rises (Figure 1). In hours whose curve value is at most 25% of the venue's daily peak, observed busyness sits 15.60 points *above* the curve (1,162 rows). In hours above 75% of the peak it sits 13.56 points *below* the curve (5,746 rows). In the middle quarters the deviations are +1.68 and –4.99.

Regressing observed busyness on the curve gives $\textit{observed} = 18.82 + 0.466 \times \textit{curve}$, with correlation $r = 0.372$ (Figure 2). Each point of curve is worth about half a point of observed busyness, and the curve explains about 14% of the variance in live readings. The readings are more spread out than the curve (standard deviation 33.2 against 26.4), and the low slope reflects the low correlation. The best forecast from such a curve shrinks it toward the mean, the regression effect in prediction [5, 6]. The 30-day test window (9 September to 8 October) shows the same pattern: $\textit{observed} = 18.62 + 0.497 \times \textit{curve}$, $r = 0.360$, with quiet hours 11.5 points above the curve and busy hours 13.9 points below. **Design decision:** a single global offset cannot move quiet hours up and busy hours down, so the correction works per venue and uses the latest reading; a slope that bends the curve is weighed in Section 6.6.

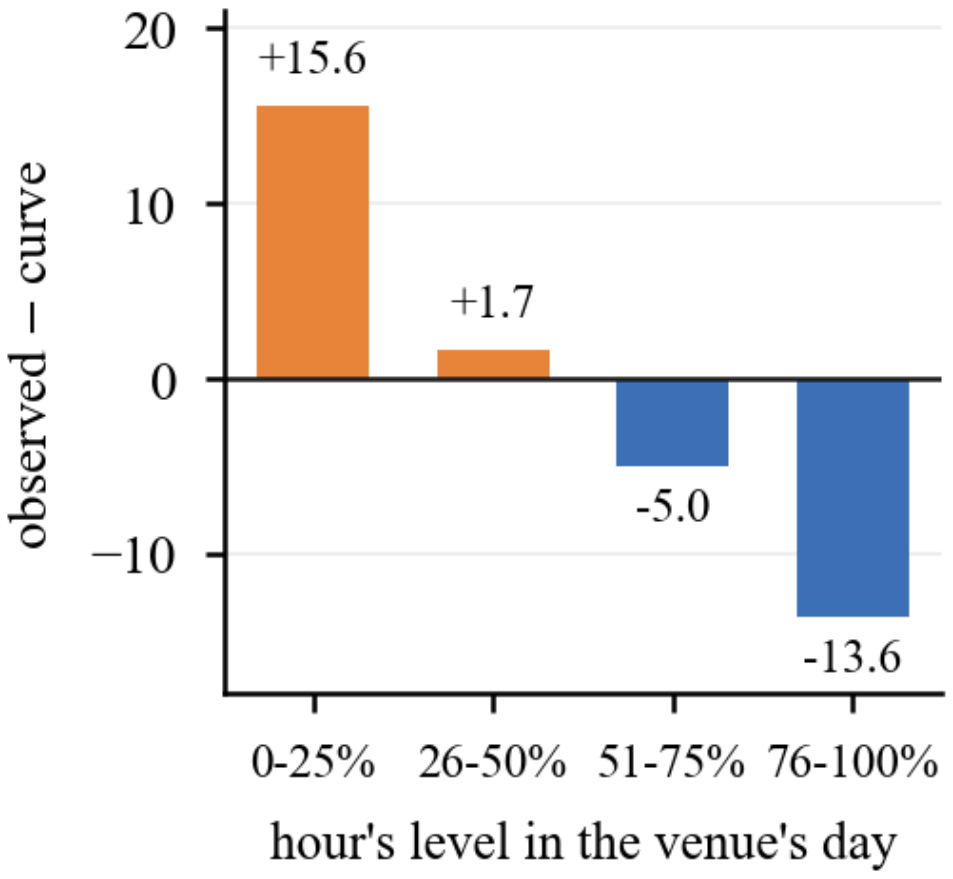

**Figure 1.** Observed minus curve, by the hour's level in the venue's own day (9,839 of the 9,903 paired rows).

### 3.2 A venue's recent state persists, then fades

In the first week of live collection (1 to 8 September) the provider's live readings were sticky: 80.9% of consecutive-hour readings of a venue were identical, and a venue's departure from its curve correlated 0.815 across one hour, 0.487 across two and 0.203 across three (Figure 3). Used as the prediction for the next hour, a reading one hour old landed within one level 92.0% of the time and within 10 points 85.9% of the time (3,165 readings). A venue's curve carries none of this information. **Design decision:** the latest reading should enter the served number directly, at a weight that decays on the same timescale.

The stickiness did not last. The share of identical consecutive readings fell to 69.3% from 9 to 25 September, 44.8% from 26 September to 2 October and 47.5% from 3 to 8 October. Over the 30-day test window the departure correlates 0.739, 0.255 and 0.158 at one, two and three hours. These data cannot show whether the early stickiness came from the provider's refresh rate or from the collector's timing.

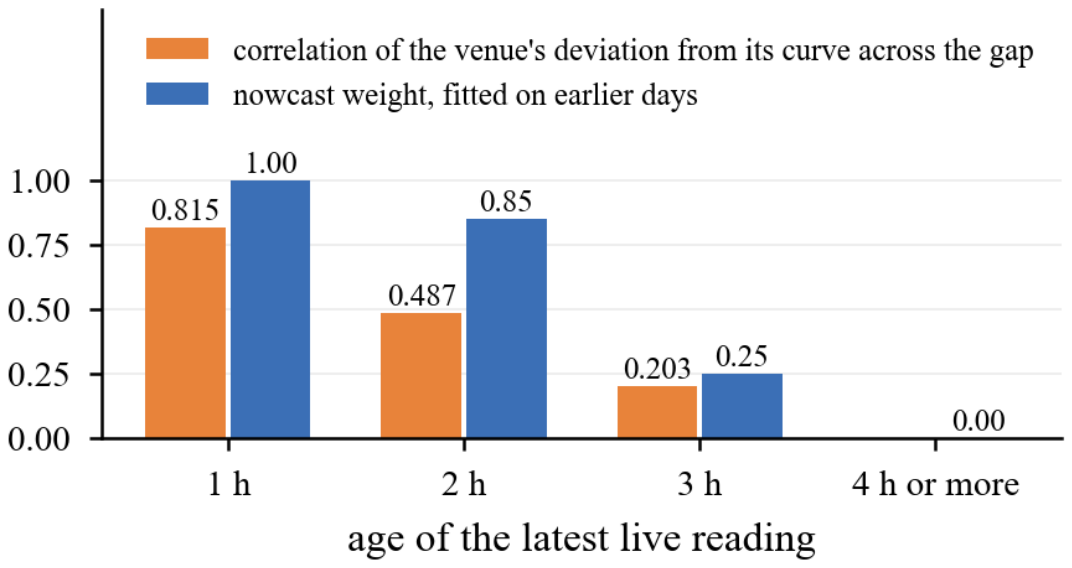

**Figure 3.** How a venue's departure from its curve persisted over 1 to 8 September, against the nowcast weights fitted on 1 to 5 September (Section 4.4). The fitted weights fall with age, more slowly than the correlation at two hours. Over the 30-day test the correlation at two hours fell to 0.26.

### 3.3 The within-10 metric rewards the grid

The provider's readings lie on a grid, or lattice, of multiples of 5, and the stored weekly value (popular times) is the provider's typical week as given, one value per venue, weekday and hour, so it sits on the same grid. In a forward split, I fitted each venue's offset on its earlier readings and scored its later ones (894 venues, 3,930 later readings) at offset weights $\lambda$ from 0 (no offset) to 1 (Figure 4).

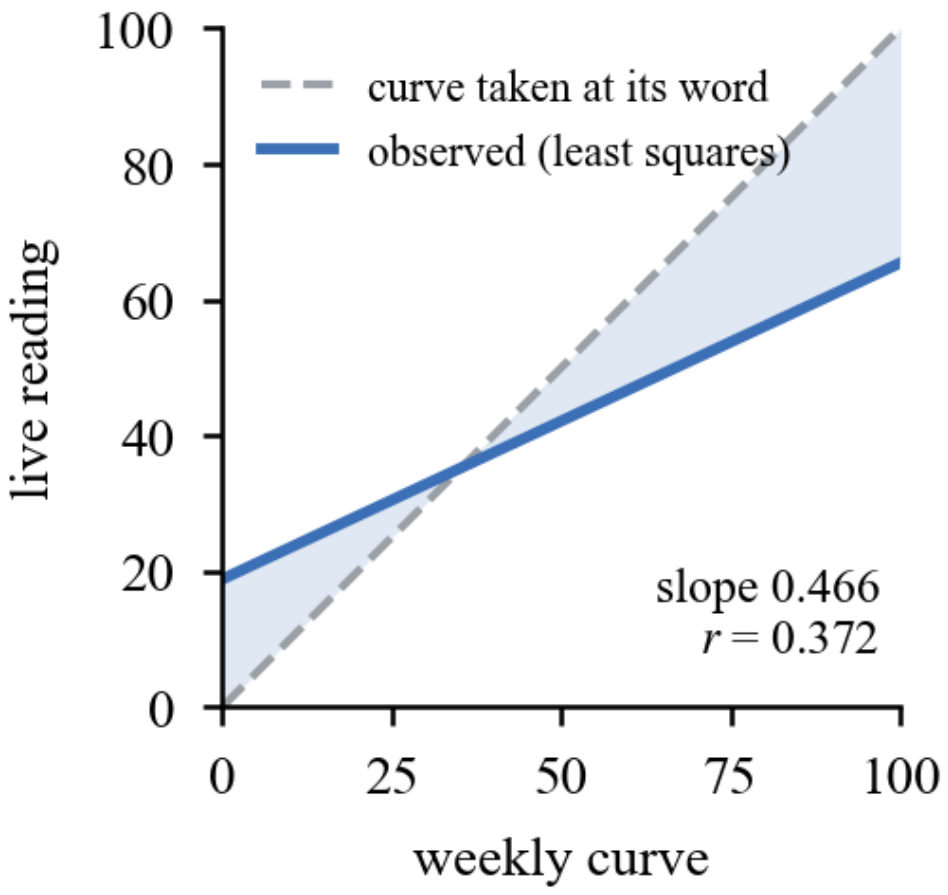

**Figure 2.** The least-squares fit of live readings on the curve (9,903 rows), against the identity line.

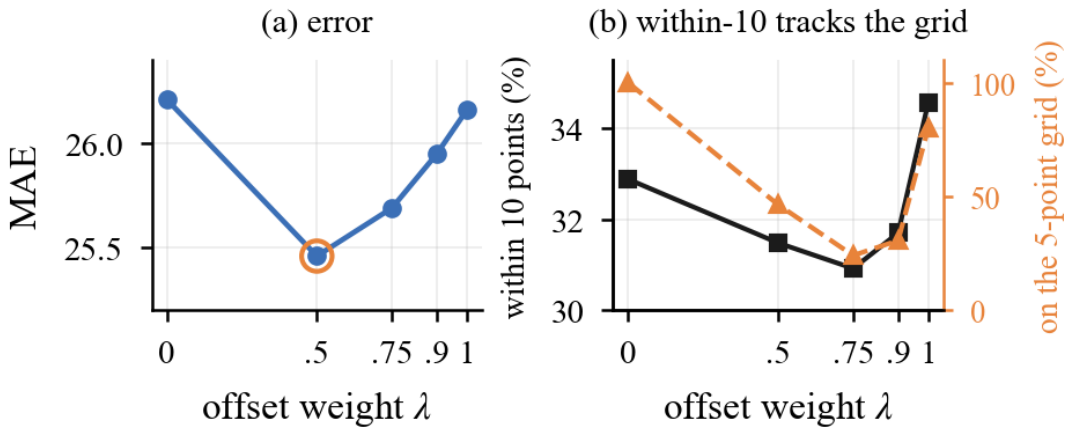

**Figure 4.** The forward offset test. (a) MAE is best at $\lambda = 0.5$. (b) Within-10 peaks at the two weights whose predictions land most often on the 5-point grid, not where the error is lowest.

MAE is best at $\lambda = 0.5$ (25.46, against 26.21 with no offset). Within-10 peaks at the two weights whose predictions land on the grid most often: $\lambda = 1$ (34.55%, 79.9% on-grid) and $\lambda = 0$ (32.88%, 100% on-grid). The median error is 20 at every weight. On grid-valued data, within-10 partly measures coincidence with the grid. **Reporting rule:** within-10 is interpreted alongside MAE. The coverage test projects both predictors onto the grid (Section 6.5), and Appendix B gives the same sensitivity for the deployed and preceding models on matched Miami rows. Other within-10 figures describe the scores actually served; small differences without a projection check should not be read as an advantage independent of the grid. Production's within-10 margins in Table 5, 24 points over popular times and over curve plus offset, far exceed the variation across these weights.

## 4 Methods

### 4.1 Definitions and problem statement

**Busyness and crowd levels.** For a venue $v$ and an hour $h$, busyness $y \in [0, 100]$ is a relative score that does not count people: 100 is the busiest that venue gets. The app rounds the prediction $\hat{y}$ and publishes it as the served number, together with its crowd level, or *band*: *Quiet* (0 to 20), *Not Busy* (21 to 39), *Steady* (40 to 69), *Busy* (70 to 84) and *Packed* (85 to 100).

**The weekly curve.** Let $c(v, d, h)$ be the provider's stored weekly value on the venue's local clock. The forecast anchor $b$ is $c$ smoothed with its previous and next clock hours at weights 0.6, 0.2 and 0.2, then rounded half up. A missing or zero neighbour is replaced by the current value, and neighbours wrap around at midnight. The popular-times baseline is $c$ itself. The smoothed curve $b$ is a whole number, though it need not be a multiple of 5.

**Problem.** Given a venue $v$, a target hour $h$, the curve $b$ and the live readings of $v$ taken strictly before $h$, produce $\hat{y}(v, h) \in \{0, \ldots, 100\}$ and its crowd level, so as to minimise error against the provider's live reading at $h$, which is itself a relative estimate. Within $k$ points is the share of predictions with $|\hat{y} - y| \leq k$. Exact level is the share whose level equals the reading's, and within one level is the share in that level or an adjacent one. Band MAE is the mean number of level steps between prediction and reading, with an adjacent level counting as one. MAE is the mean of $|\hat{y} - y|$ and bias the mean of $\hat{y} - y$, both in points. The benchmark accuracy of Section 7.2 is a within-10 rate. Here a one-hour horizon means one venue-local hourly slot: observed gaps between readings span 41 to 77 minutes at the 10th to 90th percentiles. Collection timestamps do not show when the provider's underlying measurement was taken. Longer replay horizons restrict inputs by hourly slot rather than guarantee an exact elapsed-time lead.

## 4.2 Data collection

**Table 1.** Data sources. The busyness provider is a commercial venue-busyness service; its scores are relative, 0 to 100 within each venue.

| Source | Contribution |
| --- | --- |
| **Weekly curves** | The busyness provider's typical week for each venue: 168 hourly values on a 21-point lattice of multiples of 5. These rows define the curve. |
| **Live readings** | The busyness provider's reading for one venue at one hour on a real date, collected with a provenance label (live or provider forecast) since 2026-09-01, hourly from 3 September. About 1,380 Pennsylvania venues were scheduled every hour and Miami venues at two fixed hours a day; from 27 October six cities were read hourly and from 30 October 24 more in the time left, until 25 November; the feed was all but silent from 12 to 23 October; the returning values are classified as suspect (Section 7.2). The 30-day window holds about 7,600 model-served live readings a day (realtime, with a curve above zero; Section 4.3) from 26 September to 2 October and about 4,600 a day from 3 to 8 October, after a drop on the provider's side. |
| **Weather** | Temperature, humidity, wind, condition code and rain flag at the hour, from OpenWeather. |
| **Events** | Nearest ticketed event's distance, type and attendance, and counts within 2 km, from Ticketmaster listings. Most live rows of 27 to 30 October record a failed lookup (a quota shared with the app); at the export 10 of 34 cities held no row with a nearby event. For the November retrain, professional and college games from TheSportsDB, refreshed daily: 633 on 2 November, 636 to 11 April 2027 at the export. |
| **Venue attributes** | Category, rating, review count, price level and up to three place types, from a places listing. The venue's location is used to look up weather, daylight and neighbours and is never a feature. |
| **Calendars** | Holiday, school break, holiday eve and special nights across 29 country and city scopes. |
| **Owner readings** | A venue's own live 0 to 100 report, at training weight 0.10. |
| **In-app reports** | Users' crowd reports, verified and aggregated per venue over 28 days (the feedback family of Table 3); none existed when v2.6.0 was trained or at the November export. |

**Procedure.** An hourly collector read every tracked venue's live value and stored one row per venue per hour, stamped with the venue's local clock and a provenance label. It stored a value as live only when the provider's answer flagged live data as available, and it kept six fields of each answer, never the raw answer. From 2026-09-25 the full sweep finished within the hour; before that it stopped at its 50-minute budget. From about 16:00 on 12 October the provider returned almost no live readings (about 52 hours of none, then a trickle from one venue from 20:52 on 14 October; on 17 October it confirmed a problem delivering live data in my region). Rows flagged live arrived again from 23 October (first answer 07:09 on the provider's clock), and I took the feed as restored. The later audit found strong evidence of forecast-generated values throughout this returning feed, though the provider has not confirmed its mechanism (Section 7.2). Weekly curves and context tables refreshed on their own schedules. Earlier curve snapshots were not kept, so the 30-day test (Sections 4.5, 6.1, 6.3 and 6.4) scores every configuration with the curves stored at the 8 October export, while its live inputs are limited to readings that existed when each forecast was made. The replay is therefore not fully point-in-time. On scored rows with an hour-old reading, production and rule (b) serve that reading unchanged, though the stored curve still decides which rows are scored. If the stored curves absorbed readings from the window, every configuration that reads the curve, popular times included, may score higher than it would have at the time.

**Venues added before the export.** For the November retrain (Section 7.2) the corpus grew before the 25 November export, never in a held-out city or Beijing. Name lookups added 55 venues in Denver, Seattle and Los Angeles on 18 November and 82 in 14 other training cities on 23 November, all of them read by the sweep. A *harvest* reads the provider's venue filter, which returns the typical week of every venue it already holds in an area. After Philadelphia and the Lehigh Valley on 28 September, harvests from 18 to 23 November wrote 58,049 venues new to the corpus within 20 km, then 40 km, of every training city but Beijing (9,751,560 rows), a city only if, for venues the corpus already holds, its curves matched the stored ones best at no shift of hour or day for at least 90% of compared venues (Delhi and Bangkok passed only as Appendix A records), and searches of the provider's venue index wrote 2,005 more. Apart from 1,500 that joined the hourly sweep on 18 November, the most-reviewed with a 24-hour curve in the six cities of Section 7.2's gate, 250 per city, these *harvested* venues are not read live, and the registered export leaves them out. A harvest-inclusive candidate trained on the second export below passed the same gate and did not beat a graphics-card twin of the registered candidate (+0.012 points of within 10, −0.007 to +0.033), so the registered candidate stayed. A read-only cache of the venue filter saved typical weeks for 188 more cities (no live readings). The held-out cities and Beijing among them were never opened; of the other 184, a week-alignment check, which replaced a planned peak-hour check after a dry run, refused two, three within 80 km of Philadelphia or the Lehigh Valley kept no venues, and 179 cities (321,345 venues, 53,980,920 typical-week rows) fed a third candidate under a rule fixed after the export and before its features were prepared. Its fit stopped when the PC shut down and was not rerun, so it received no gate score.

**Size.** When the delta model was trained, the corpus held 3,912,357 rows (3,454,955 weekly and 457,402 realtime) across 34,784 venues in 34 cities, collected between 2026-03-10 and 2026-05-18. Realtime rows were scarce: 457,402 observations over 18,442 venues comes to 25 per venue across 168 weekly slots (26.3 on 2026-09-06: 466,179 rows over 17,722 venues after the 2026-09-05 duplicate-venue merge). At the 25 November export the corpus held 3,219,457 realtime rows, 2,762,440 (85.8%) of them provider-labelled live readings, and 228,214 venues: 21,713 found, 192,696 harvested, 1,500 harvested and read live, 8,122 not found, 97 duplicates and 4,086 with no status. The registered export holds 6,653,953 training rows and 435,407 held-out-city rows in 48 columns. A second export from the same moment adds the harvested venues' 32,370,168 typical-week rows, for 39,024,121 training rows in all.

**Integrity.** Unique keys enforce one weekly row per (venue, weekday, hour) and one realtime row per (venue, date, hour). Before those keys existed, I found and repaired three faults, in the clock hour, duplicate rows and impossible months (Section 4.7.2). Every forecast accuracy figure in this paper postdates that repair. A later repair cleared 3,246,456 weekly rows of the weather of their collection moment; the shipped model had been trained on those rows before the repair. The 457,402 realtime rows collected before provenance was recorded cannot be separated into live readings and provider forecasts, so they stay marked *unknown*. At the export they are 457,017 rows from 10 March to 18 May, and feature preparation leaves them out of the November retrain. “Live” in this paper means the provider-labelled readings collected since 2026-09-01 (hourly from 3 September). Of the 2,762,440 at the export, 169,341 come before the outage, up to 12 October, and are called *real readings* below: earlier provider live estimates, with no independent headcount validation. The 2,593,093 from 23 October carry the same live flag but are classified by the label audit as *suspect readings*. The other six came from one venue on 14 and 15 October, during the outage. Throughout this paper, *generated readings* names the inferred origin of the suspect values, not a mechanism the provider has confirmed (Section 7.2).

## 4.3 Variables and controls

**Table 2.** Variables and controls.

| Type | In this project |
| --- | --- |
| **Independent variable** | The serving configuration or model that produces the number (Sections 4.4, 4.5 and 5.1): weekly curve, curve + offset, curve + offset + nowcast, two persistence baselines, rule engine, delta model v2.6.0, incumbent v2.5.0 (the previous production model). |
| **Dependent variables** | Within one level, exact level, band MAE (the mean number of levels between predicted and observed), MAE, $R^2$, within 10 and within 15 points, bias. |
| **Controlled: the rows** | Every configuration is scored on the identical held-out readings, rebuilt through the production serving code. |
| **Controlled: time** | The offset and nowcast weights are fitted on 2026-09-01 to 09-05. The main evaluation covers 2026-09-09 to 10-08; the first test covered 09-06 to 09-08. |
| **Controlled: geography** | Miami, Tokyo and Barcelona never enter the shipped delta model’s training, and each learner-comparison fold leaves out the city it scores. Temporal tests use a venue’s earlier readings, never the scored reading or a later one. |
| **Controlled: population** | Scored rows must be *model-served* (realtime, curve above zero), a test made by one function shared by trainer and evaluator. |
| **Reference** | A constant “Not Busy” (a score of 30, the band’s midpoint), which shows how much a do-nothing answer earns on the level metrics. |

## 4.4 System design

Three data sources feed two pipelines (Figure 5). The online pipeline served every venue with a curve from 26 September until 1 November, when production switched to model mode (Section 5.1). The offline pipeline trains and evaluates the delta model. The ship gate at the end of this section is the one the model retrained in November had to pass, although version 3.0.0 was later deployed by an explicit exception (Section 7.2).

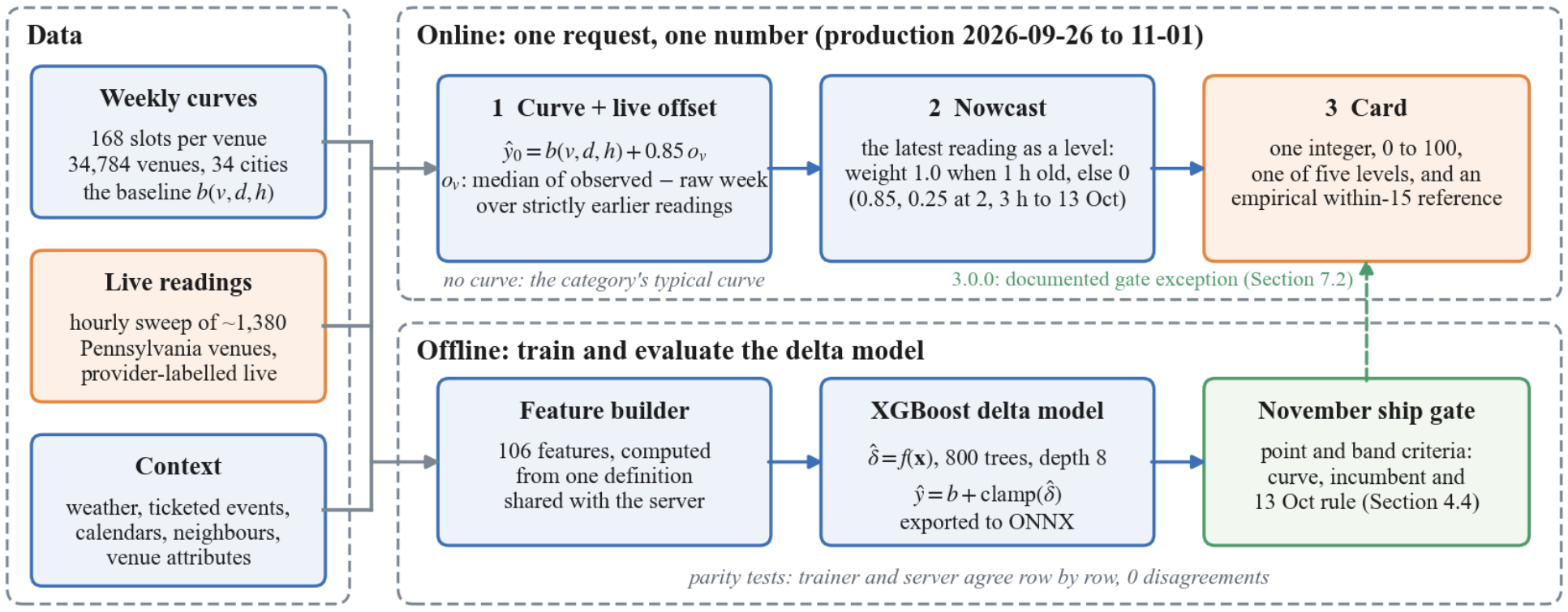

**Figure 5.** The historical online serving path (2026-09-26 to 11-01) and offline model pipeline. The feature and tree counts shown are v2.6.0’s; 2.8.0 uses 104 inputs and 3.0.0 103 (a constant one dropped), each 2,000 trees of depth 10. The November ship gate shown was added after the August model shipped. Version 3.0.0 was deployed by an explicit exception (Section 7.2).

**Online correction.** For each venue, let the offset $o_v$ be the median of (*observed* – $c$) over its newest 20 live readings at slots with a positive stored weekly value $c$, all taken within 28 days strictly before the scored hour. Clamp the median to ±50 and use 0 if there are fewer than two readings. The offset is measured against the unsmoothed stored value $c$, while Equations (1) and (2) use the smoothed anchor $b$, as production does. Let $r_v$ be the most recent reading from an earlier hour and $a$ its age in hourly slots. The served number is

$$\hat{y}_0(v, h) = b(v, d, h) + 0.85 \cdot o_v, \tag{1}$$

$$\hat{y}(v, h) = (1 - w_a) \cdot \hat{y}_0(v, h) + w_a \cdot r_v, \tag{2}$$

each step rounded and clipped to [0, 100] as in production, with nowcast weights $w_1 = 1.0$, $w_2 = 0.85$, $w_3 = 0.25$ for readings one, two and three hours old, and $w_a = 0$ for $a \geq 4$. The offset weight and all four nowcast weights were chosen to minimise MAE on 2026-09-01 to 09-05 and then held fixed through the 30-day test (served from 26 September, replayed before that; Section 4.5). On 13 October the two- and three-hour weights were set to zero (Section 6.3). With $w_1 = 1.0$, a reading one hour old is served unchanged: for fresh readings the fit chose the “repeat the last reading” baseline of Section 3.2, and the offset takes over as readings get older. The forward test of Section 3.3, on a different split, preferred an offset weight of 0.5 to this fit’s 0.85. The card publishes a confidence, which is an observed within-15 rate (Sections 5.2 and 6.3). Section 5 lists every serving step and input.

**Offline delta model.** The model predicts how an hour departs from the curve, $\hat{\delta} = f(\mathbf{x})$, from 106 input features in eleven families, all listed in Table 3. Features intended to reveal the target directly are excluded, following Kapoor and Narayanan’s taxonomy [10]; a weather fault found after training is recorded in Section 4.2. The learner is XGBoost [4], which uses gradient-boosted decision trees: each tree splits the rows on one input at a time and outputs a small correction, and 800 trees up to 8 splits deep add up to the prediction (learning rate 0.01, subsample 0.9, column subsample 0.8, minimum child weight 7, L1 0.5, L2 1.0). The training loss was squared error. The November retrain kept those settings except for the size, 2,000 trees up to 10 splits deep, which was chosen on training cities before any of its test readings were scored (Section 7.2). The score is rebuilt by a fixed *score chain*, then clipped to [0, 100] and rounded:

$$\hat{y} = \text{round}(\text{clip}(b + 0.5\, o_v + \text{clamp}(\hat{\delta}, \pm 50), 0, 100)). \tag{3}$$

On the geographic holdout $o_v = 0$, because the offset uses provider-labelled live readings and these spring rows come from before them. The v2.6.0 ship gate scored the delta with a ±30 clamp and without rounding (Table 6), and Section 6.2 also scores the model exactly as Equation (3) writes it.

**Ship gate.** The November candidate had to pass the point and band gates below. Earlier models faced whatever gates were in use at the time, and the September correction shipped on three test dates. Version 3.0.0 later shipped by an explicit exception instead of a gate pass (Section 7.2).

- *Point gate:* on the 39,752 eligible Miami readings, beat the curve by 5 MAE or 0.10 $R^2$, with an MAE no higher than the curve’s. The

incumbent’s saved predictions covered a different holdout, so the two checks against the incumbent were left to the band gate.

- *Band gate:* on at least 1,000 held-out live readings over 5 or more dates in the six cities read every hour (Section 7.2), it must:
  - score higher than rule (b) of Section 4.5 on within one level, with the date-block 95% lower bound above –1 point (a noninferiority margin);
  - meet the same –1-point noninferiority bound on within-10;
  - beat the weekly curve on within one level (lower bound above 0) with band MAE no worse;
  - not fall below the rule engine on within one level;
  - hold every city with 300 or more readings within 2 points of rule (b) on within one level;
  - raise MAE by at most 1 point over rule (b).

## 4.5 Evaluation protocol and statistics

- **Time holdout.** The served number is scored on every model-served live reading from 2026-09-09, the day after its first test, to 2026-10-08, the day of the export: 119,939 readings over 30 dates at 1,754 venues (Philadelphia 63,225, Lehigh Valley 49,503, Miami 7,211). Two persistence baselines are scored alongside it: rule (a), the newest earlier reading if it is at most 12 hours old, or popular times otherwise; and rule (b), the hour-old reading, or curve plus offset if there is none. The first, three-day test, 4,183 readings from 2026-09-06 to 09-08 (Lehigh Valley 3,615, Miami 568), is reported alongside it; those dates also informed the design of the nowcast (Appendix A).
- **Geographic holdout.** The delta model is scored on the *gate slice*: the 67,249 realtime rows that have a usable curve in the three held-out cities. This is a whole-city holdout [15], and it is also the project’s validation set (Section 6.2).
- **Cross-validation.** Leave-one-city-out over the 30 training cities, which is the block design recommended for spatially structured data [15]. Beijing, the 34th city in the corpus, has no v2.6.0 training rows.
- **Reproduction.** Every geographic-holdout number is recomputed from the saved model and holdout by scripts that pin seeds and thread counts. The same scripts also produce the intervals and the learner comparison (Tables 8 and 12).
- **Statistics.** Live-reading intervals come from date-block bootstraps, which recompute each result on 2,000 random redraws of whole observation dates [15]. Geographic-holdout intervals use the two-way cluster bootstrap of Table 8. Tables 4 and 5 use the per-reading rows of the 30-day window, so each interval resamples 30 date blocks. Readings of one venue on one night are correlated, and the date blocks carry that correlation: on the exact-level margin over popular times they make the interval about 4 times wider than it would be if readings were independent, about 16 times the variance. A two-way bootstrap that resamples venues and dates together widens the intervals further (for production minus rule (b), by about 31% on the exact level and 17% within 10), and where this changes a conclusion, Table 5 says so. In the results tables, within one level is reported with exact level and band MAE beside it, because a constant scores nearly as high on it (Section 6.1).

## 4.6 Reproducibility safeguards

Following common reproducibility practice [14], training pins the device, thread count and seed, and a test confirms that two CPU runs on the same data produce bit-identical predictions. The graphics-card fits of Section 7.2 carry no such guarantee: 2.8.0 was fitted on the CPU, but 3.0.0, which serves now, was fitted on the graphics card. The model is exported to ONNX, a portable format for trained models, and served in-process through ONNX Runtime [13]. The trainer and the server compute each feature family from a single definition, and tests require the two to agree on every row. A test requires the offline replay used for every live score to publish exactly what serving publishes on the same inputs.

The train/serve parity faults of Section 4.7.2 were the hardest to see, so the safeguards built since are tests that training and serving agree:

- the ONNX export verifies feature order, and serving refuses a model file listing a feature it cannot build;
- before any fold is fitted, a run with no city held out must reproduce the shipped category features bit for bit, and a control that rebuilds them the old, leaky way must be caught;
- the curve smoothing, the neighbour features (on 8,006 readings), the live features, the game features and 62 calendar, weather and event columns are each computed by trainer and server on shared test data, with zero disagreements allowed;
- the collector’s event values match serving’s on 400 listings;
- the band replay, a replay of the serving code (Section 4.7.5), must match serving’s output on every row;
- a leak test changes every reading at or after a row’s hour, its own label included, and none of the row’s inputs may move;
- the serving responses of the shipped model must match recorded answers under every switch combination.

## 4.7 How Starling was built, December 2025 to November 2026

The forecast grew over a year with the app. Flock began in December 2025 as an app for making plans with friends; the repository’s first commit is dated 18 January 2026. By 23 February 2026 its map showed a crowd heatmap and a crowd card on each venue’s pin, filled with placeholder numbers. On 1 March a rule engine began estimating each venue’s crowd from its kind and the hour, with diners peaking at breakfast and lunch, juice shops in the morning and closed venues detected; refined since, it answers wherever the model cannot (Section 5.2). The data and the models came next, from the first collector on 10 March to the November retrain: the spring-trained model, rebuilt after an August audit, gave way in September to a correction built on live readings, then to a simpler rule in October and to the model again in November. Dates are Eastern time.

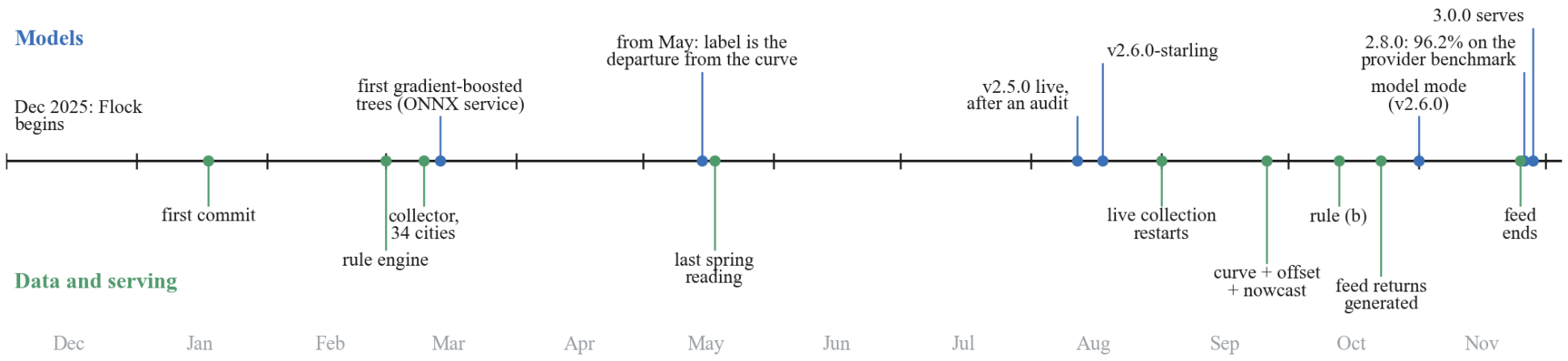

**Figure 6.** How Starling was built, December 2025 to November 2026: the models above the line, the data and the serving path below it. The dates are those of Sections 1.4 and 4.7.

### 4.7.1 Corpus and first models (March to May 2026)

The first collector, committed on 10 March 2026, widened its city list to 34 that day. From the start it gathered two kinds of row from the busyness provider: weekly rows, one typical week per venue of 168 hourly values on the provider’s 0 to 100 scale, and realtime rows, one reading per venue-hour on a real date. Event listings were attached that week, and a model pipeline with an ONNX inference service followed on 14 March. In early May the collector reached the 13 of its 34 cities not yet tried: a probe of 100 venues in each found 996 of 1,300 (76.6%), and those entered the corpus. Beijing (37 of 100 found) stayed thin and holds no rows in v2.6.0's training data, so 30 cities train the model and three are held out (Section 4.5).

The first models predicted busyness directly, with the venue's popular-times curve among their inputs. One such 80-feature model scored far higher on validation than on held-out cities: it had learned to copy the curve, and coordinates acted as a lookup table for its five training cities. That result set three design decisions that still stand. Coordinates were dropped as features. Cross-validation holds out a whole city at a time. And the label became the *delta*, how far the hour departs from the venue's own curve, with the served score the curve plus a clamped correction. On 10 May, v2.2.1 read the curve from the server's table, the first fix making training and serving agree (train/serve parity). No accuracy figure from before August is used as evidence: the corpus was later repaired (Section 4.2).

### 4.7.2 An end-to-end audit, and v2.6.0 (August 2026)

In August I audited the whole pipeline and found two silent failures. The model had never loaded in production, because the package that reads its ONNX file was missing from the server, so the rule engine had answered every request. The collector had written no rows since 19 May while reporting success, because its provenance check compared zero rows written with zero rows labelled. Both now fail loudly. On 12 August, v2.3 trained on the rows production serves, realtime rows with a usable curve, because weekly rows carry a delta label of zero, which had taught earlier models to shrink every correction. v2.3 to v2.4 failed their gates, and v2.5.0 shipped that afternoon. The next six days went to the data and the pipeline:

- *Train/serve parity* (14 August). Serving did not build training's inputs: live predictions used coordinates 0, 0, serving read all of a venue's place types where training read the first three, and the event-size estimator had drifted from the one that labelled the corpus. A parity break now stops the model loading.
- *The clock* (15 August). The weekly collector stored the provider's slot number as the hour; the provider's day runs from 06:00, so slot 18 was local midnight. A database fix corrected 3,536,360 rows; a row with no declared clock is now refused.
- *A second audit* (15 August). A read-only pre-retrain audit listed 21 findings, 8 of them blocking, among them 491,100 duplicate rows, an impossible month on 62.9% of rows and a gate that scored rows production never serves. All eight were fixed before the next run.
- *Provenance* (15 August). The 457,402 spring realtime rows cannot be split into live readings and provider forecasts; two attempts failed against null controls. Those rows stay marked unknown, and since 4 September training excludes them by default.
- *A category leak* (16 August). Two category features had been fitted on every city, so a held-out city helped build its own scores. They are now refitted without it.

The first retrain with every stage checked shipped as v2.6.0-starling on 18 August (Table 6). The gate's old within-10 floor of 29.2% predated the clock fix, so it was replaced by a measurement, the incumbent's 19.3% on Table 6's rows, which v2.6.0 beat at 20.7%. Of two copies, trained on a CPU and a GPU within 0.02 MAE of each other, the CPU copy shipped as its run reproduces bit for bit.

### 4.7.3 Alternatives tested, and the decisions they produced (August to September 2026)

After v2.6.0, each newly fitted model faced a recorded gate before it could ship, and each result is recorded so the experiment is not repeated. Changes to serving were judged by their own evaluations, among them September's three-day test (Section 6.1) and November's replays (Section 7.2).

- *Calendar features* (19 August). Varying the month alone moved v2.6.0's raw correction by 27.31 points on average, against 5.92 for the hour: with one spring of data, calendar features had absorbed collection drift. v2.7, without month and season, failed its gate (MAE 29.89, within-10 19.9%), so v2.6.0 stayed; the November retrain swaps month features for live readings (Section 7.2).
- *Calibration* (20 August). About 40 output corrections were fitted on the earliest 30% of dates and scored on 46,101 later rows; one, a quantile display map, went live on 28 August, and when September's live readings showed it cost within-one accuracy it left the served number, from 26 September to 1 November (Section 6.6).
- *Hour ranking* (20 August). Within one venue-night the model ordered two hours correctly 62.7% of the time and the curve 63.1%, over 31,498 pairs, so the app's “go later” advice reads the curve and stays silent below a 10-point gap.
- *Event provenance* (20 August). 22 of 34 cities had no row with a nearby event: no events were collected there. A provenance column now tells a measured absence from a missing lookup.
- *Game nights* (30 to 31 August). Games of seven teams became six features. Game nights are 7.1 points busier in the labels, but the spring training data held about 19 days of games, and the features did not move within-10. They stay switched off until the retrain.
- *The two-head model* (5 September). It had separate heads for weekly and live rows. Held to the verified live labels then available, it lost to the shipped model, and a model given 304,000 more rows of the same kind lost to one trained without them in a single paired run (Section 6.6). Both results pointed to the venue's own recent readings as the input to build.
- *The curve's range* (6 to 8 September). The poor calibration of Section 3.1 invited a slope correction; it lowered MAE but cost within-10, so the system keeps the per-venue offset (Section 6.6). The same week measured what coverage is worth (Section 6.5), which made adding venues with a curve the collector's first job.

### 4.7.4 Live collection (September to November 2026)

Live collection restarted on 1 September for about 1,400 venues in Philadelphia and the Lehigh Valley, and every row carried a provenance label. The sweep went hourly from 20:08 on 3 September (00:08 UTC on the 4th), at seven minutes past each hour, and took its last live reading on 25 November; from 23 October the provider's answers were generated (Section 7.2). An open-hours filter skipped venues their own curve said were shut, cutting the mean sweep from 1,414 calls to 993. From 5 September, Miami, one of the three held-out cities, was read at two fixed hours a day for the gate. From 6 September the venues users opened led every sweep, and from 25 September calls ran in parallel, up to eight at once, so the full sweep finished inside the hour. The pool of provider-labelled live readings grew from 4,223 on 4 September to 9,339 over 1,228 venues on 6 September.

### 4.7.5 The switch to curve, offset and nowcast, and the November retrain (25 September to 28 November 2026)

On 25 September a replay of the serving code (the band replay) over every live reading in the 8 September export first measured what the card is scored on: whether the served number lands in the same crowd level as the live reading. As served, v2.6.0 with the display map landed within one level 57.4% of the time on 7,920 readings, and a reading one hour old predicted the next within one level 92.0% of the time. Eleven causes of error were ranked by the points each could recover, and the two largest needed no retrain. Two serving switches followed: the curve plus 0.85 of the trailing offset, and the nowcast of Equation (2), with weights fitted on 1 to 5 September and scored on 6 to 8 September. They went live at 18:55 on 26 September, on the three-day result in the last row of Table 4. On 25 and 26 September the retrain's split rule and thresholds were committed (Section 7.2), and on 26 September the retrain was rehearsed (Section 6.7). On 8 October a fresh read-only export scored the switches on every live reading since 9 September (Section 6.1). On 13 October, when persistence baselines showed a two-hour reading no longer helped, production switched to rule (b), the simpler rule the retrain gate compares against (Sections 6.1 and 6.3). On 1 November it switched to model mode: v2.6.0-starling with the display map, offset and nowcast of Section 5.2.

I built the November retrain on 25 and 26 November, from an export taken on 25 November, the day live collection ended; it was gated and went live on the evening of 26 November. Feature preparation was rewritten to stream through the export in slices, so it fit my PC’s 62 GB of RAM, with outputs proven identical on the registered export. A probe on training cities chose the size (Section 7.2). The registered candidate trained on the CPU in under three hours; the two larger candidates went to a graphics card, whose memory the largest did not fit. Before the ship on 26 November, the category curves and the zero-curve hours were measured again under the new model, and the tests that had recorded v2.6.0’s answers recorded the new model’s. At 2,000 trees the model file is 71 MB, shipped compressed at 11 MB, and takes 8.5 to 10.3 seconds to load against v2.6.0’s 0.7. The masked-copies model (2.9.0, Section 7.2.3) followed overnight, and its refit (98 MB, 15 MB compressed) was fitted on 27 November. On 27 November I identified the November result as agreement with provider labels, held the refit and kept 2.8.0; RA, a retrain whose live labels are real readings only (Section 7.2.3), replaced it as 3.0.0 on 28 November (Section 7.2).

#### 4.7.6 Collecting the data, and asking for it (September and October 2026)

The forecast’s readings came from the provider’s API through Flock’s hourly collector (Section 4.7.4), stored with their provenance and never redistributed. A survey of open occupancy data found no public set that pairs a busyness score with counts of people, so the replication of Section 6.8 and its extensions use counts alone: 33 sources and 9,053,604 stored hourly records, credited in the acknowledgements. The 15 core datasets were analysed under a plan and two amendments, each hashed before its own data were downloaded (the second, adding the KIT Library, after the earlier results were known); the 18 extensions are exploratory, and of 247 imported campus Wi-Fi access points, 153 qualified for scoring.

Where a licence was missing or unclear, I asked. On 14 and 15 October I wrote to city transport and footfall teams (Wellington, York, Toronto, Amsterdam), university groups (KIT Library, Munich, UCL’s GeoDS, Unisport Bern, Kassel), pool, gym and venue operators (Zurich, SWM Munich, Fitnesspark, The Cliffs) and occupancy companies (Occuspace, hystreet, TouringPlans, NickOccupancy). KIT Library granted its Seatfinder counts, through its API and with credit, and the St. Gallen and Geneva university libraries their own. Wellington City Council allowed non-commercial use with credit. Fitnesspark declined, so its counts, and a public archive of them, were left out, and York’s portal, which refuses scripted requests, was asked by email rather than worked around. The others had not granted use at the time of writing.

## 5 What Goes into the Model

### 5.1 Two ways the number is made

Production has made the number in two ways, and most results in Section 6 score one of them or a baseline beside them. From 26 September to 1 November 2026 production served the *online correction* of Equations (1) and (2), built from the venue’s own weekly curve, its trailing offset and its latest earlier live reading. In that mode the model stays loaded but is not run, so weather, events, calendars and neighbours do not reach the number. *Model mode*, the code’s default and production’s since 1 November, runs the delta model. Until 26 November this was v2.6.0-starling, which takes exactly 106 inputs, listed by family in Table 3, followed by 2.8.0-starling until 28 November and 3.0.0-starling since then (Section 7.2). If the model files fail to load, a *rule engine* answers instead (Section 5.2, step 1).

v2.6.0, the shipped model of Sections 4 to 7.1, was trained on 1,934,988 rows from 30 cities, with weekly rows at weight 0.05 and spring realtime rows (provenance unknown) at 1.0, and with coordinates, venue identifiers, the venue’s own curve and provenance columns excluded.

**Table 3.** Every input of the delta model v2.6.0-starling (106 features), by family, with its source at serving time, refresh rate and use in the shipped trees. *Splits*: the family’s share of the 167,758 decision splits in the 800 trees; *roots*: trees that split on the family first; both counted from the shipped ONNX file. The last three rows are not inputs of v2.6.0: the venue’s curve is the anchor, and the families marked † are built for the November retrain.

| Family | Features | Source at serving | Refresh | Use in the shipped trees |
| --- | --- | --- | --- | --- |
| **Time (19)** | hour, weekday, month; sine and cosine of each; weekend; Friday or Saturday after 18:00; lunch, dinner, late night, morning; four season flags | The venue-local clock of the hour being scored | Every request | 12.4% of splits; 349 roots, 274 of them on month. Split gain: month 20.1%, its sine and cosine 4.8% |
| **Daylight (3)** | daylight hours, hours after sunset, after-sunset flag | Solar estimate from the venue’s latitude and the month | Every request | 11.2% of splits; 22 roots. Daylight hours alone 6.6% |
| **Holidays (6)** | holiday, school break, holiday eve, special night, special-night boost and suppress weights | Ten US federal holidays a year, US school-break windows, and 31 national holiday calendars with 1,351 dated special nights over 29 scopes (2025 to 2028) | Regenerated yearly | 1.1% of splits; 55 roots, all on the suppress weight |
| **Weather (18)** | temperature, humidity, wind, rain flag; nine condition groups; temperature anomaly against a latitude-band by month climate table; four weather interactions | Current conditions keyed to about 1 km; a missing reading becomes the climate norm | Cached 30 min per location | 19.5% of splits; 140 roots. Humidity, anomaly, temperature and wind each 3.8% to 4.6% |
| **Events (16)** | any event within 2 km; nearest event’s attendance and its log, and distance; its type as five flags (arts, family, music, sports, other); count, total attendance and its log within 2 km; large event; event × weekend, dinner, bar | Ticketed events under way at the scored hour within 2 km; a failed lookup enters as no event | Cached 1 h | 1.3% of splits; 5 roots |
| **Category curves (2)** | typical value of the venue’s category at this weekday and hour; the same, refined by price and rating tier | Tables fitted on the training corpus, shipped in the model’s metadata | Fixed until retrain | 9.5% of splits; 17 roots |
| **Neighbours (2)** | log count of venues with a curve within about 830 m; their mean curve value at this weekday and hour, the venue itself excluded | Stored weekly curves of nearby venues | Cached 24 h | 13.8% of splits; 33 roots. Second and third most split-on features (7.1% and 6.7%) |
| **Venue (5)** | category (13 classes), price level, rating, review count and its log | The venue’s places listing; missing values take the corpus median, or 0 reviews | Every request | 20.0% of splits; 95 roots. Log review count is the most split-on feature (9.3%) |
| **Place types (30)** | one flag for each of the 30 most common place types, from the venue’s first three types | Same listing | Every request | 9.4% of splits; 84 roots |

| Family | Features | Source at serving | Refresh | Use in the shipped trees |
| --- | --- | --- | --- | --- |
| **Feedback (4)** | mean crowd report, log report count, has-report flag, mean error of past predictions | Per-venue aggregate of verified in-app reports from the last 28 days | Cached 1 h | Never split on: no verified report existed at training time |
| **Row type (1)** | realtime or typical-week row | Always 1 at serving | Constant | 1.9% of splits, 0 roots; split gain 6.1%; dropped for the retrain |
| **Own curve (0)** | refused as an input | The busyness provider’s typical week, smoothed 0.6 / 0.2 / 0.2 | Rebuilt after each hourly sweep, to 25 November | The model predicts the departure from this curve, and the served number adds that departure back |
| **Live readings† (5)** | last earlier reading minus the target hour’s smoothed curve, and its age; trailing offset and its count; the curve one hour earlier | The venue’s own live readings strictly before the scored hour | Hourly, to 25 November | 47% of a candidate’s split gain in the September rehearsal |
| **Sports games† (6)** | a tracked team plays today; number of games; evening game; home game; distance to the home arena; arena within 10 km | Public sports schedules, for venues within 60 km of a tracked arena | Daily | 0.02% of split gain in the September rehearsal |

**Reading the last column.** Split gain, a feature’s share of the reduction in training error, is recorded for the month features (month, its sine and cosine) and the row-type flag; for the other features Table 3 counts splits. A split count measures how often the trees consult a feature. It favours continuous features with many cut points over binary flags, so it ranks families roughly. Ten features are never split on and cannot affect the output: the four season flags, the holiday flag, the four feedback aggregates and the family-event flag.

**Training and serving, side by side.** Four differences between training v2.6.0 and serving it in model mode are recorded. The row-type flag is always 1 at serving. From September on, month takes a value the spring corpus never held, and the climate table covers March to May, so the temperature anomaly is served as 0. The neighbour arithmetic became the training definition on 26 September, after the model shipped. Lastly, the shipped model’s weekly rows each carried the weather of their collection moment. None of the four touched the online correction, but all four affected v2.6.0 when it made the model-mode number from 1 to 26 November.

## 5.2 The serving path

The six steps below are the path production followed from 13 October to 1 November, when it served rule (b) of Section 4.5; the paragraphs after them describe what model mode changed from 1 November. For a venue $v$ at hour $h$:

1. *Fallback.* If the model files fail to load, the rule engine answers using the hour, weekday, rating, review count, price level, place types and weather. If the venue has no positive curve value at that hour, the rule engine answers in the same way, but since 14 October a venue with no curve at all and 200 or more reviews gets its category’s typical curve (Section 6.5).
2. *The weekly curve* $b(v, d, h)$, rounded and clipped to $[0, 100]$.
3. *The trailing offset* $o_v$ of Section 4.4, at weight 0.85, each reading measured against the unsmoothed stored weekly value at its own hour.
4. *The nowcast.* The newest live reading from an earlier hour, if it is at most 12 hours old, pulls the number toward itself with weight 1.0 when it is one hour old and 0 after that (before 13 October, the weights of Section 4.4 applied).
5. *The level.* *Quiet* up to 20, *Not Busy* to 39, *Steady* to 69, *Busy* to 84, *Packed* from 85.
6. *The confidence.* The card publishes the within-15 rate, on the 30-day window of Section 6.1, of the arithmetic that produced the number. From 13 October to 1 November this was 83.0% when an hour-old reading entered and otherwise 42.7%. The second figure was the within-15 rate of curve and offset alone over all 119,939 readings; it was not yet calibrated on readings without an hour-old reading.

In model mode, which production has used since 1 November (under v2.6.0 until the retrain replaced it; Section 7.2), step 2 becomes the curve plus the model’s departure clamped to ±50. A *display map* (straight lines through 40 points pairing equally ranked v2.6.0 scores and live readings) reshaped the scores without changing their order until 10 November, and a *one-point push* moves rounded scores outside 25 to 65 one point toward the nearer end of the scale. The offset enters at weight 0.5, and the nowcast uses weights fitted on the model’s own output. Since 07:31 on 23 November two switches have changed model mode. First, for v2.6.0, outside its training months of March to May, the answer is the model’s mean over those three months. Second, an hour whose curve is 0 gets the model at a curve of 0 plus the offset, without the nowcast, rather than the rule engine; 2.8.0 and 3.0.0 also use the model at those hours. Both switches were chosen on 23 to 29 October and scored on 30 October to 5 November of the export behind a 5 November rehearsal of the retrain (Section 7.2.1; 558,808 model-served readings; an earlier audit had read both weeks), on readings the provider had generated (Section 7.2). There the month average took within 10 from 78.64% to 83.00% (+4.36, interval 3.64 to 5.03), MAE from 7.70 to 6.89 and bias from +1.60 to −0.16, and the zero-curve rule took within 10 from 8.0% to 80.6% on 5,235 readings. Two thirds of the month average’s gain came at venues with fewer than 20 earlier readings. Generated readings are 0 wherever the provider’s forecast is 0, while 78% of the 5,090 real readings of September and October at hours whose stored curve is 0 are above 0. On 1,831 real readings at zero-curve hours in Philadelphia and the Lehigh Valley, 2.8.0 and 3.0.0 each named the crowd level 44.6% of the time, against 21.9% for the rule engine. Their mean absolute errors were 35.0, 35.2 and 30.7 points, so the models name the level more often but miss by more. The card shows the level, so the rule stays. Its candidate, the category curves, missed by less but named the level less often and failed its rule (Section 7.2). Since 28 November the offset and the nowcast have been empty (Section 7.2).

The fixed post-model offset and nowcast in the preceding paragraph apply to v2.6.0. Versions 2.8.0 and 3.0.0 take the offset and latest reading as model inputs; for them, serving skips the additional 0.5-weight offset, and the artifact-specific nowcast table does not apply. Their live departure input is the latest earlier reading minus the target hour’s smoothed curve, rather than minus the earlier hour’s curve. With no reading input, the four reading-based features take their defaults, the previous-hour curve remains available, and the model’s clamped correction is added to the target curve, rounded and then given the one-point push. Equation (3) describes the historical v2.6.0 chain.

At start-up the server requires a recorded ship decision, either a gate pass or an explicit override such as 3.0.0’s. It refuses a model if the decision is missing, if its feature list names a feature serving cannot compute, if its ONNX input or output shape disagrees with its metadata, or if its published accuracy record is malformed, and in that case it serves the rule engine.

## 5.3 What the model never sees

No input identifies or locates a person. The only coordinates involved are the venue’s, and they are excluded as features: latitude reaches the model only through daylight, the climate band, the special-night rule and the neighbour box. A signed-in user’s account number reaches the predictor only as the key of a per-user rate limit, and the training export has no user column. In-app feedback enters as four per-venue aggregates, which the shipped model never splits on. No crowd service reads data from Flux, the venue sensor of the companion paper [17].

# 6 Results

Sections 6.1 to 6.3 test H1 to H3 in turn. Sections 6.4 to 6.7 add the forecast horizon, coverage, ablations and the rehearsal of the retrain, and Section 6.8 repeats the analyses on public counts. Together these sections report the original analyses and the later checks, which are identified explicitly. The 30-day window of Sections 6.1, 6.3 and 6.4 (9 September to 8 October) comes before the outage, so its readings are real readings in the sense of Section 4.2. Section 7.2 reports the November retrain, what its 96.2% benchmark accuracy measures and how the models perform on earlier live estimates.

## 6.1 H1: the served number on held-out live readings

**Table 4.** The served number and its comparators on 119,939 live readings over 30 dates (2026-09-09 to 10-08), none of which informed the offset and nowcast weights (fitted on 09-01 to 09-05); every row uses the curves stored at the 8 October export. Rows (a) and (b) are persistence baselines; (b), found on this window, is not out of sample. Production and the baselines carry 95% date-block intervals. Bold marks the best 30-day value. Bias is mean predicted minus observed. The last row is production's first, three-day test.

| Configuration | Within one level ↑ | Exact level ↑ | Within 10 ↑ | Band MAE ↓ | MAE ↓ | Bias |
| --- | --- | --- | --- | --- | --- | --- |
| **Production to 13 Oct: curve + offset + nowcast** | 78.4% (77.9–78.9) | **54.9%** (53.9–55.7) | **55.2%** (53.9–56.2) | 0.772 | 18.00 (17.73–18.28) | −1.24 |
| (b) Hour-old reading, else curve + offset (production 13 Oct to 1 Nov) | **78.9%** (78.3–79.6) | 54.7% (53.6–55.5) | 54.9% (53.4–56.0) | **0.756** | **17.68** (17.38–18.03) | −1.16 |
| (a) Reading up to 12 h old, else popular times | 74.3% (73.4–75.0) | 53.2% (52.0–54.1) | 55.1% (53.6–56.2) | 0.866 | 20.05 (19.67–20.50) | +0.48 |
| Curve + offset, no nowcast | 70.5% | 34.4% | 31.2% | 1.058 | 24.55 | −1.45 |
| Popular times (stored weekly value) | 64.8% | 30.2% | 30.9% | 1.155 | 26.40 | +4.89 |
| Rule engine | 60.6% | 22.1% | 19.6% | 1.287 | 29.63 | +3.95 |
| Before: v2.6.0 as served (map on) | 58.3% | 30.8% | 26.9% | 1.337 | 30.94 | +13.94 |
| *Constant “Not Busy” (reference)* | *75.2%* | *14.8%* | *24.5%* | *1.270* | *28.37* | *−11.82* |
| *Production on the first test (4,183 readings, 09-06 to 09-08)* | *78.8%* | *56.0%* | *53.8%* | *0.735* | *17.06* | *−0.98* |

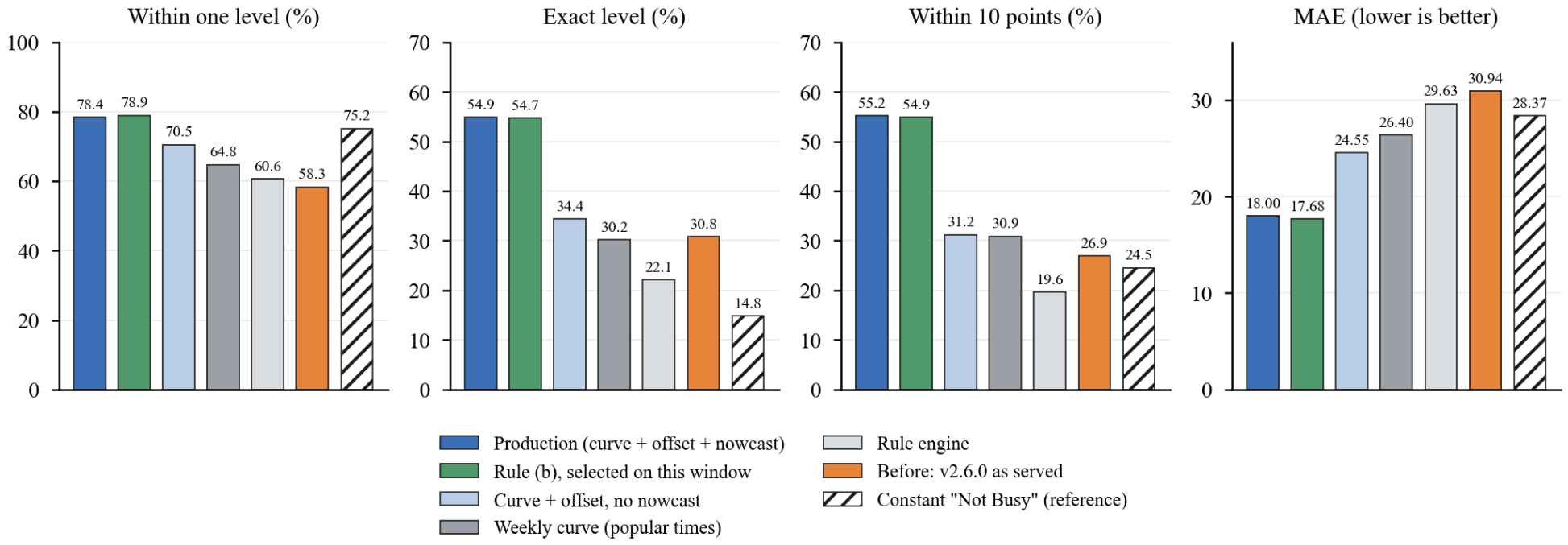

**Figure 7.** The retrospective correction and comparators on 119,939 live readings over 30 dates (9 September to 8 October 2026), using curves stored on 8 October. Rule (b) was selected on this window.

Against the configuration it replaced (Table 4, Figure 7), MAE fell 42% and the bias went from +13.9 to −1.2. Against popular times, one hourly slot ahead and on the provider's 0 to 100 readings, MAE is 31.8% lower and the exact level 24.7 points higher. The constant row sets the floor. Real venue-hours peak at both ends of the scale (36.6% *Quiet* and 17.0% *Packed*), and “Not Busy” sits within one level of three of the five levels, so a constant scores 75.2% within one level while naming the exact level 14.8% of the time (band MAE 1.270 against 0.772). The constant tied production on within one level in the three-day test, but over the month production beats it by 3.1 points.

**Across the month.** The lead over popular times holds in every period and on every weekday. Production names the exact level 52.5% of the time from 9 to 25 September (39,000 readings, before the online correction went live), 55.7% from 26 September to 2 October (53,287, live) and 56.7% from 3 to 8 October (27,652, after the provider's live readings thinned; Section 4.2), against 29.2% to 32.2% for popular times. By weekday it ranges from 54.4% to 56.7%, Friday and Saturday included, against 28.0% to 32.5%. Part of the rise reflects a larger share of hour-old readings as the sweeps sped up (35.3%, 55.5% and 52.6% of readings); with that share held at the month's average, the three periods' rates are 59.0%, 53.0% and 54.8%. Miami was read at two fixed hours a day, eight hours apart, so its served number was curve plus offset alone, and the nowcast's gain is a Pennsylvania result (112,728 readings).

**Table 5.** Production minus each comparator on the same 119,939 readings, in points, with 95% date-block intervals over the 30 dates. Negative MAE margins favour production. † The interval includes zero under the two-way venue × date bootstrap (exact −0.05 to 0.58; within 10 −0.05 to 0.69).

| Production minus | Within one level | Exact level | Within 10 | MAE |
| --- | --- | --- | --- | --- |
| (b) Hour-old reading, else curve + offset | −0.58 (−0.79 to −0.30) | +0.24 (0.03 to 0.51)† | +0.30 (0.02 to 0.65)† | +0.32 (0.15 to 0.44) |
| (a) Reading up to 12 h old, else popular times | +4.1 (3.6 to 4.7) | +1.7 (1.3 to 2.2) | +0.1 (−0.1 to 0.4) | −2.05 (−2.31 to −1.85) |
| Popular times (stored weekly value) | +13.6 (12.3 to 14.7) | +24.7 (23.1 to 25.8) | +24.3 (22.3 to 25.7) | −8.40 (−9.02 to −7.70) |
| Curve + offset, no nowcast | +7.9 (6.9 to 8.7) | +20.5 (18.9 to 21.7) | +24.1 (22.0 to 25.5) | −6.54 (−6.96 to −6.05) |
| Rule engine | +17.8 (16.7 to 18.6) | +32.8 (31.3 to 33.9) | +35.6 (34.0 to 36.8) | −11.63 (−12.08 to −11.02) |
| Before: v2.6.0 as served | +20.0 (18.7 to 21.5) | +24.1 (22.6 to 25.4) | +28.3 (26.5 to 29.6) | −12.93 (−13.72 to −12.14) |
| *Constant “Not Busy”* | +3.1 (1.1 to 5.1) | +40.1 (39.0 to 41.0) | +30.7 (28.9 to 32.0) | −10.37 (−11.33 to −9.45) |

Every Table 5 interval outside rows (a) and (b) excludes zero, under the two-way bootstrap too, and this includes the within-one-level margins that the three-day test could not settle. **H1 is supported.**

**Where the accuracy comes from.** Where the venue had been read in the hour before (readings 41 to 77 minutes apart, 10th to 90th percentile; throughout this paper “one hour ahead” means the next hourly slot, not a fixed 60 minutes), production served that reading at full weight. Those rows make up 48.3% of the window and carry 92% of the exact-level gain over popular times and 96% of the MAE gain. On 24.7% of all readings the value was unchanged from the hour before, and the served number reproduces it exactly. Rule (a), the latest reading or else popular times, reaches 53.2% exact. Rule (b), the hour-old reading or else (on 52% of readings) curve plus offset, is level with production on the exact level and ahead of it within one level (0.6 points) and on MAE (0.32); the difference comes from the two- and three-hour nowcast weights (Section 6.3). Over all 119,939 readings, the smoothing and the offset together lift within one level by 5.7 points over popular times and cut MAE by 1.85.

**The gain holds where the value moved.** On the 59,681 readings whose value differed from the venue’s previous reading, production reaches 41.0% exact against 30.0% for popular times. On the 28,325 of those that had an hour-old reading, it reaches 52.9% against 29.1%.

## 6.2 H2: the delta model on cities it never trained on

H2 moves from the online correction to the delta model, and from live readings to the spring rows of the three held-out cities, which are scored as the geographic holdout of Section 4.5.

**Table 6.** Point accuracy on the 67,249-row gate slice, scored as the v2.6.0 ship gate scored it: the predicted delta clamped at ±30 and not rounded, with $o_v = 0$ because the held-out rows predate provider-labelled live readings (display map off).

| Predictor | MAE ↓ | $R^2$ ↑ | Within 10 ↑ |
| --- | --- | --- | --- |
| Weekly curve alone | 31.48 | −0.075 | 19.2% |
| Incumbent v2.5.0 | 30.77 | −0.043 | 19.3% |
| **Delta model v2.6.0** | **29.42** | **+0.040** | **20.7%** |

The model beats the curve by 2.06 MAE (6.5%) and 0.115 $R^2$, and the incumbent by 1.35 MAE. $R^2$ crosses zero, making this the first version to beat the labels’ mean on these cities, though it is a best-of-several result on the validation set. The gain holds in every held-out city (Figure 8): 2.26 MAE in Miami, 2.21 in Barcelona and 1.72 in Tokyo (within-10 23.6%, 20.9% and 16.9%). These cities have been the project’s holdout since March and have gated every version from v2.2 on, and the serving clamp and one-point push were fitted on the first 30% of their dates, so they are its validation set. The November retrain added a time holdout (Section 7.2). Table 12 (Section 6.6) refits XGBoost, LightGBM, ridge regression and a category average on the same inputs, untuned and two cities at a time; LightGBM scores slightly better than XGBoost there.

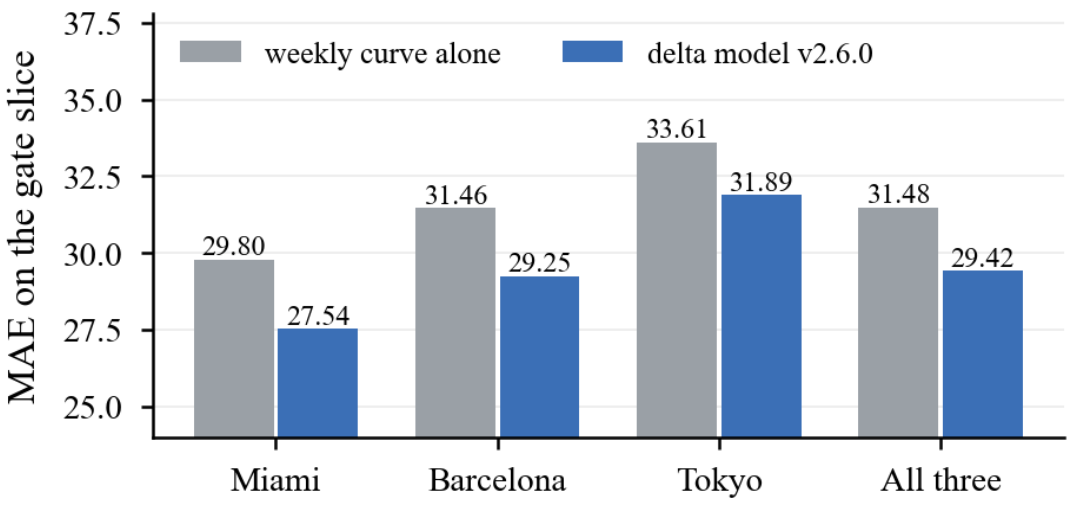

**Figure 8.** Delta model against the weekly curve on each held-out city of the gate slice.

On the same rows, measured on the five-level scale (Table 7), the model wins in every column: +2.6 points of exact level, +4.3 within one level and, on average, 0.086 fewer levels of error.

**Table 7.** Level accuracy on the gate slice, with the delta clamped at ±50 and not rounded, and a score of exactly 20 counted as *Not Busy* (display map off). Production counts 20 as *Quiet*; on that ladder the gains are +2.5 exact, +4.4 within one level and 0.089 fewer levels.

| Predictor | Exact ↑ | Within one ↑ | Band MAE ↓ | MAE ↓ |
| --- | --- | --- | --- | --- |
| Weekly curve | 22.9% | 57.7% | 1.315 | 31.48 |
| **Delta model** | **25.5%** | **62.0%** | **1.230** | **29.35** |

Scored exactly as Equation (3) writes it, with the ±50 clamp and rounding, the model reaches MAE 29.35, $R^2$ +0.042 and within-10 21.7%, a point above Table 6, which used a ±30 clamp and no rounding.

**Table 8.** The delta model’s margin over the weekly curve on the gate slice, with 95% intervals from a paired two-way cluster bootstrap (2,000 resamples, stratified by city) that resamples venues and city × month × weekday blocks. MAE and within 10 are scored as in Table 6, the level metrics as in Table 7.

| Held-out rows | MAE | Within 10 | Exact level | Within one level |
| --- | --- | --- | --- | --- |
| All three cities | −2.06 (−2.75 to −1.44) | +1.51 (0.44 to 2.65) | +2.61 (1.55 to 3.79) | +4.31 (2.93 to 5.80) |
| Miami | −2.26 (−3.50 to −1.13) | +1.87 (−0.01 to 3.93) | +2.62 (0.65 to 4.78) | +4.83 (2.39 to 7.70) |
| Barcelona | −2.21 (−3.22 to −1.27) | +2.54 (0.38 to 4.87) | +4.27 (2.19 to 6.55) | +3.68 (1.79 to 5.76) |
| Tokyo | −1.72 (−2.69 to −0.83) | +0.50 (−0.66 to 1.85) | +1.71 (0.46 to 3.23) | +3.98 (2.01 to 6.17) |

The holdout has no venue or date column, so I recovered both clusters. Venues come from static attributes: the daylight feature, an exact function of latitude and month, identifies 2,644 venue groups, and among the 1,948 with typical-week records no weekday-hour slot appears twice. The rows carry no dates, so city × month × weekday is the finest available proxy for date. The dependence is temporal. Date blocks widen the MAE interval 7.4 times compared with treating rows as independent, while venues alone widen it 1.4 times. $R^2$ gains 0.115 (0.079 to 0.154), band MAE falls 0.086 (0.058 to 0.116), and against the incumbent v2.5.0 MAE falls 1.35 (1.00 to 1.72). Every margin excludes zero overall and in every city except within-10 in Miami and Tokyo, so the claim for H2 rests on MAE and the level metrics.

Scored out of fold by models that never saw their city, the 369,076 served realtime rows give MAE 27.54, $R^2$ 0.127, within-10 22.8% and within-15 33.3%. When the model is refit the same way and scored 15 days forward within the 30 training cities (103,254 realtime rows), it scores MAE 29.02 against the curve’s 30.23 (within-10 20.7% against 20.4%), and $R^2$ 0.078 against 0.016.

Compared with prior work, the model’s 6.5% gain uses no recent history, whereas BysGNN’s larger reductions read the previous 24 hours at every venue [7]. The model’s $R^2$ of +0.040 is positive at a granularity where the section-level forecasts a day or more ahead in the nearest peer-reviewed occupancy study have $R^2$ near zero and often below it [2]. Those studies use other data and horizons, so these comparisons place the result without ranking it. **H2 is supported on the held-out cities, which are also the validation set.** The model learned from spring rows of unknown provenance, and on provider-labelled live readings the online correction of Section 6.1 gives the stronger number, so production served that correction from 26 September to 1 November (Sections 6.1 and 4.7.5).

## 6.3 H3: the value of a reading by its age

Back on the 30-day window of Section 6.1, the served number’s accuracy depends largely on how recently the venue was read (Figure 9). Over those 30 days, 48.3% of readings (57,900 of 119,939) had an hour-old reading, and on those the served number lands within 15 points 83.0% of the time, within one level 88.6% and on the exact level 77.0%, with an MAE of 9.99. With a reading two hours old, within-15 falls to 40.7% (14,778 readings), and with one three hours old to 38.6% (7,794), level with curve and offset on the same rows (39.7% and 38.7%). With no reading in the last 12 hours it is 44.4%. On the three-day test the two-hour figure was 62.8%, which the card published as its confidence until 8 October, but over the month nearly all of a reading’s value sat in its first hour.

The month also changed the weights. On the 14,778 readings whose latest reading was two hours old, curve plus offset alone beat the nowcast at weight 0.85 by 2.73 MAE (25.83 against 28.56, interval 1.41 to 3.63) and by 4.5 points within one level (2.4 to 6.1), and the nowcast was no better than popular times on MAE (27.34). Its weight had been fitted on 1 to 5 September, when consecutive readings were identical four times in five. At three hours the 0.25 weight made no measurable difference. **H3 is supported:** a reading’s value falls with its age: repeated at full weight, an hour-old reading gives an MAE of 9.99, while a two-hour-old one at weight 0.85 does worse than curve plus offset alone. On 13 October production’s two- and three-hour weights were set to zero, so from then until 1 November it served rule (b), the retrain gate’s comparator (Section 7.2).

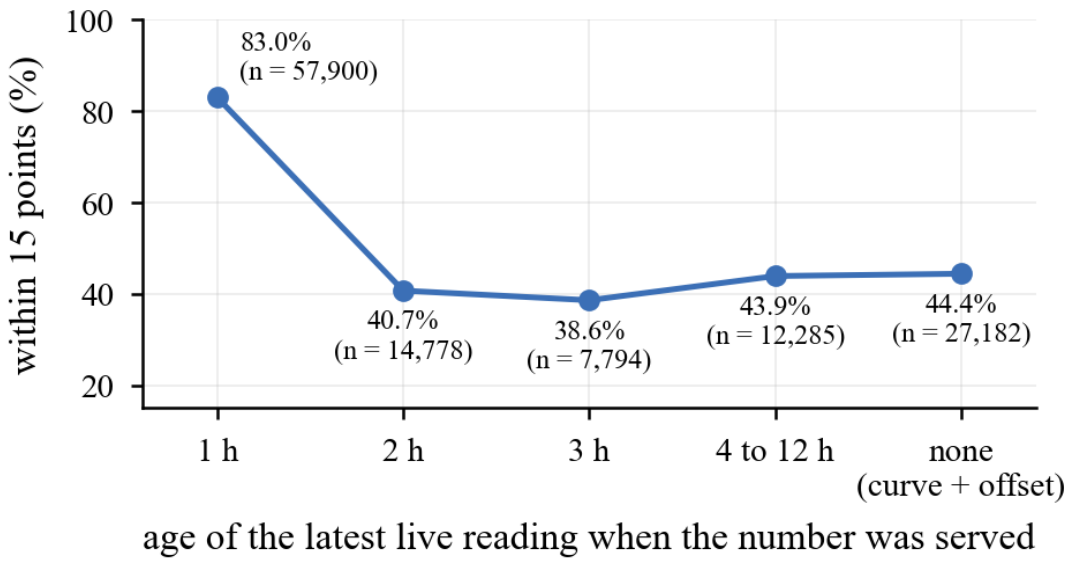

**Figure 9.** Accuracy by the age of the latest reading, over the 30-day window (119,939 readings). From 13 October to 1 November the card’s confidence was the one-hour rate when an hour-old reading entered, and otherwise 42.7% (Section 5.2, step 6).

## 6.4 How far ahead

Beyond the one-slot headline, each of the 119,939 readings was forecast again as if from $h$ hours earlier, using only the readings that existed at that time (Table 9). At two or more hours ahead the latest reading is too old to use, so rule (b) serves curve plus offset. That number stays ahead of popular times at every horizon up to a day: by 3.0 to 3.4 points of exact level, 4.7 to 4.9 points within one level and 1.2 to 1.4 points of MAE, with date-block intervals that exclude zero. Within 10 is the exception (0.6 to 0.8 points lower), which is the grid effect of Section 3.3.

**Table 9.** Accuracy by forecast horizon on the same 119,939 readings, with rule (b), production’s rule from 13 October to 1 November: the hour-old reading at full weight when the forecast is made one hourly slot ahead, and curve plus offset otherwise, using only readings from hourly slots at least $h$ hours before the scored hour. Persistence is the newest of those readings, at any age; at 24 hours it is often the same hour the day before.

| Hours ahead | Served exact ↑ | Served within one ↑ | Served MAE ↓ | Popular times exact | Popular times MAE | Persistence exact |
| --- | --- | --- | --- | --- | --- | --- |
| 1 | **54.7%** | **78.9%** | **17.68** | 30.2% | 26.40 | 53.2% |
| 2 | 33.6% | 69.7% | 25.02 | 30.2% | 26.40 | 32.3% |
| 3 | 33.5% | 69.6% | 25.09 | 30.2% | 26.40 | 30.3% |
| 6 | 33.5% | 69.6% | 25.13 | 30.2% | 26.40 | 28.4% |
| 12 | 33.4% | 69.5% | 25.15 | 30.2% | 26.40 | 28.5% |
| 24 | 33.2% | 69.5% | 25.18 | 30.2% | 26.40 | 33.1% |

## 6.5 What coverage is worth

Sections 6.1 to 6.4 score only venues that have a curve of their own, so the next question is what having one is worth. *Coverage* means a venue has its own curve. A venue without one fell to the rule engine until 14 October. Since then, if it has 200 or more Google reviews and a category named by its place types, it gets that category’s typical curve. The category curve beat the rule engine on every scored slice: on 75,715 Philadelphia readings at 557 venues with each venue’s own curve withheld, MAE was 26.78 against 29.84 (−3.06, date-block interval −3.42 to −2.73) and the exact level 28.7% against 21.1% (+7.6, 6.9 to 8.6), with the same direction in the Lehigh Valley and Miami. The comparison below predates that switch.

A delta model cannot score venues that have no curve, so I compared the model path with the rule engine that served those venues. Both were scored on the same 5,025 provider-labelled live readings in Pennsylvania, at venues with their own curve (Table 10, Figure 10).

**Table 10.** The two serving paths on the same 5,025 live readings (display map on, as served then).

| Path | MAE ↓ | Within 10 ↑ | Within 15 ↑ | Median error ↓ | On-grid |
| --- | --- | --- | --- | --- | --- |
| **Model path** | 28.22 | **31.7%** | **41.5%** | 21 | 41.5% |
| Rule engine | 30.04 | 20.3% | 29.2% | 27 | 19.8% |
| Stored curve alone | **26.61** | 30.0% | **41.5%** | **20** | 100% |

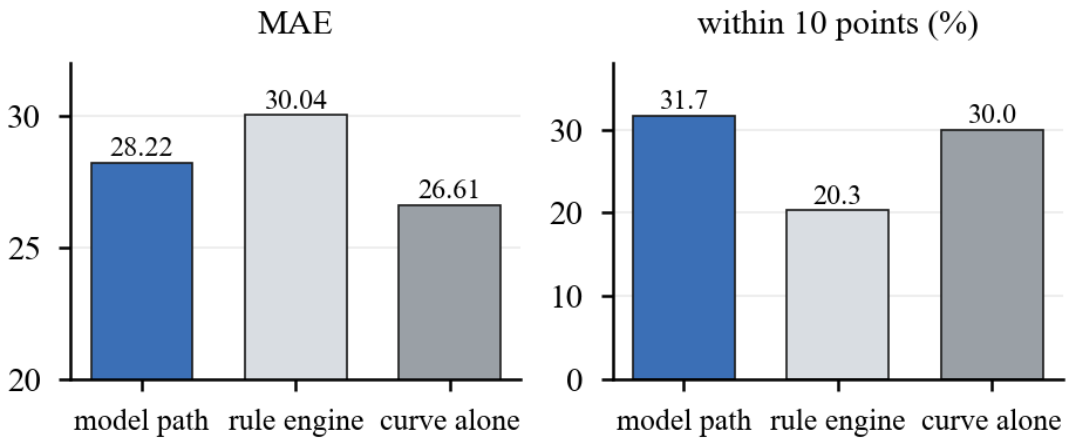

**Figure 10.** The model path and the rule engine on the same 5,025 live readings, with the curve alone for reference.

Through the model path, coverage is worth 1.82 MAE, 11.4 points of within-10 and six points of median error. Events were disabled in both paths, so their value is not measured here. Projected onto the grid (Section 3.3), coverage is still worth 11.2 points of within-10, so the result is not a grid effect. The stored curve beats the model path on MAE by 1.61 but loses on within-10: on these bimodal labels the two metrics reward different predictions.

## 6.6 Ablation experiments

Each test changes one part and holds the rest fixed.

**Nowcast and offset.** Table 4 reports their separate contributions. Smoothing alone lowers within-10 from 30.9% to 26.4%, and adding the offset brings it back up to 31.2%. The grid sensitivity of Section 3.3 explains why a smaller MAE does not have to raise this hit rate.

**Carrying the latest departure.** An exploratory check scores the predictor that does best on public counts (Section 6.8) on the same 119,939 provider rows. That predictor is the smoothed target curve plus the previous-hour reading’s departure from its own smoothed curve, with the departure clamped to ±50, and the result rounded and clipped to 0 to 100. Where there is no previous-hour reading, it falls back to rule (b)’s curve plus offset. MAE is 19.22 against rule (b)’s 17.68, a loss of 1.53 points (95% date-block interval 1.38 to 1.70), and exact-level agreement is 47.7% against 54.7%. On the 57,900 rows with a previous-hour reading, MAE is 13.17 against persistence’s 9.99, with exact-level agreement of 62.4% against 77.0%. Only 26.6% of the complete policy’s predictions lie on the 5-point grid: within-10 is 47.0%, or 51.8% after projection onto that grid, against rule (b)’s 54.9%. This comparison was specified after the original results were known and uses the same 8 October curve snapshot as those results. Among these tested provider-data rules it supports persistence, while the public-count comparison favours carrying the departure (Section 6.8).

**Shrinking the curve directly.** The direct remedy for the poor calibration of Section 3.1 is to shrink the curve toward the mean. I measured this on the 9,903 paired rows (Table 11, Figure 11).

**Table 11.** Corrections of the curve’s calibration on 9,903 paired rows. The per-venue rows are fitted and scored on the same readings (in-sample).

| Predictor | MAE ↓ | Within 10 ↑ |
| --- | --- | --- |
| Curve alone | 26.86 | 31.6% |
| Curve + one global mean offset | 25.88 | 28.9% |
| Global slope correction | 25.49 | 21.8% |
| Per-venue offset, half weight (in-sample) | 23.18 | **35.9%** |
| Slope + per-venue offset (in-sample) | **22.55** | 27.2% |

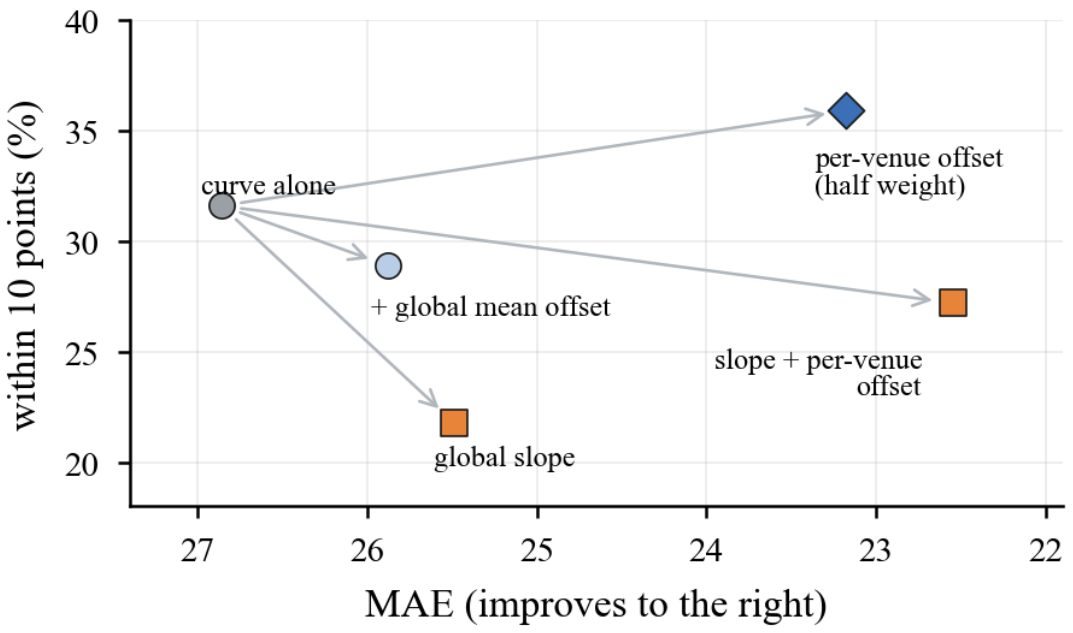

**Figure 11.** The corrections of Table 11. Corrections that narrow the spread (squares) improve MAE but cost within-10. The per-venue offset, the form of Equation (1), here at half weight, improves both.

Every correction that narrows the spread improves MAE but costs within-10, so the system uses the per-venue offset. A leave-one-out test over 688 venues (11,804 held-out readings) shows the same pattern. A per-venue slope improves MAE by a further 0.99 over the per-venue offset but costs 3.19 points of within-10, while the offset improves MAE by 1.56 over the curve alone (25.97 to 24.41) at a cost of 0.1 point of within-10. On 8,895 September live readings, the half-weight offset moves MAE from 25.90 to 24.53 and the exact level from 32.1% to 38.0%, on all five days and in both the Lehigh Valley and Miami.

**The display map.** From 2026-08-28 to 09-26 the 40-point map of Section 5.2 sat between rounding and the crowd level. On 46,101 later held-out-city rows that it was not fitted on, it raised within-10 by 8.4 points and MAE by 3.15. September’s live readings reversed that verdict: the map cost 10.5 points of within one level (57.4% with it against 67.9% without, on 7,920 readings), and from 26 September to 1 November the served curve plus offset bypassed it. Model mode applied the map until 10 November, when production switched it off. Over 869,975 live readings it had lowered within one level from 94.3% to 89.8%, but these rates were measured on readings that appear to have been generated by the provider, so they are not counted as forecasting accuracy (Section 7.2).

**Volume against depth.** A paired test scored two models on 17,322 later rows. One was trained with the scored venues’ earlier history (304,000 more rows), while the other had never seen those venues. In a single run, the model with the extra history scored 27.63 MAE against 27.14, worse by 0.49. A two-head variant, which learns the weekly curve and the departure separately, shows the limit:

- trained on the unknown-provenance pool, it beats the shipped model by 0.88 MAE (95% interval 0.51 to 1.27);
- held to the 4,223 verified labels available at the time, it loses by 1.59 MAE (interval 0.86 to 2.45).

These runs suggest that more rows alone do not fix the error. Besides sample size, they also change provenance and training population, so the causal contribution of readings per venue is still unresolved.

**The learner.** To test the choice of XGBoost, I held the features, target and score chain fixed and changed only the learning algorithm (the learner), rotating across the three held-out cities (Table 12). Each fold gives a learner 135,000 to 165,000 rows from two cities, far fewer than the shipped model’s 1.93 million rows from 30, so the shipped model appears for reference. Neither boosted model was tuned, and with seeds and thread counts pinned, two runs gave identical predictions.

**Table 12.** Four learners and the weekly curve, with the same 106 features, target and score chain (Equation (3)), each learner trained on two held-out cities and scored on the third, pooled over the 67,249 gate rows. Bold marks the best learner in each column.

| Learner | MAE ↓ | $R^2$ ↑ | Within 10 ↑ | Exact ↑ | Within one ↑ |
| --- | --- | --- | --- | --- | --- |
| XGBoost, the settings of Section 4.4 | 29.97 | 0.000 | 21.4% | 25.1% | 60.7% |
| LightGBM | **29.80** | **+0.010** | **21.7%** | **25.3%** | **61.1%** |
| Ridge regression | 30.18 | +0.003 | 20.3% | 24.1% | 59.9% |
| Category-by-hour mean delta | 31.61 | −0.095 | 19.7% | 23.3% | 57.7% |
| Weekly curve alone | 31.48 | −0.075 | 19.2% | 22.9% | 57.7% |
| *Shipped v2.6.0 (30 other cities)* | *29.35* | *+0.042* | *21.7%* | *25.4%* | *62.0%* |

LightGBM beats XGBoost by 0.18 MAE (0.07 to 0.29) and scores 21.7% within 10 against its 21.4%. Ridge regression is within 0.21 MAE (−0.02 to 0.49) but loses 1.09 points of within-10 (0.54 to 1.72) and 1.01 of the exact level, and a category-by-hour average is no better than the curve. The shipped model beats every learner by at least 0.45 MAE, but it had 30 cities against two and far more rows, so the comparison cannot separate the two effects.

## 6.7 The retrain, rehearsed

The November retrain (Section 7.2) added the venue’s recent readings to the model’s inputs; this was its first rehearsal. Scored on the first test’s 4,183 readings (6 to 8 September), a model trained with five live features on 3,579 earlier live readings reached 79.7% within one level, +21.2 points over v2.6.0 as served (95% interval 15.8 to 24.2). The features were the last reading’s departure and its age, the trailing offset and its count, and the curve one hour earlier; they carry 47% of its split gain and are worth +10.0 points of within-10 over the candidate without them. It trailed production by 12.2 points of within-10 (interval −16.3 to −2.7) and by 1.9 MAE. Treated as independent, the 4,183 readings give intervals of 19.3 to 23.1 and −14.3 to −10.1; the date-block intervals imply variances about 5 and 10 times larger, the estimates Section 7.2’s power calculation uses. The band gate refused it on the MAE guard and the three-date sample, and the within-10 criterion of Section 4.4 was added so that such a loss is refused on its own.

## 6.8 The findings on public real counts

Every figure above is measured against the provider’s estimates. To see how counted crowds behave, I repeated the analyses on 15 datasets of counts and occupancy estimates under an analysis plan whose pass rules were fixed and hashed (fingerprinted, so any later change would show) before any count was downloaded. Two amendments, each hashed before its data were fetched, added datasets and horizons; the second, which added the KIT Library, was written after the results under the plan and the first amendment had been computed. The datasets (Table 16) are hourly pedestrian counters in nine cities, trail counters in two, hourly entries at 61 New York subway stations, and people inside a university gym and in six reading areas of the KIT Library in Karlsruhe (Wi-Fi seat estimates the library calibrates on head-counts), used with the library’s permission. Together: 5,321,507 hourly records (training spans and scoring windows) in 315 dataset-site series (Melbourne’s two periods counted separately; physical sites not deduplicated) in seven countries, of which the main analysis scores 1,787,058 active hours (eight-week curve at least 10). Each site was rescaled to 0 to 100 by its training-period 99th percentile (clipped at 100), curves were built from the eight weeks before each scored day, offsets and carried departures are clamped to ±50, and intervals are week-block bootstraps (Table 13, Figure 12). Appendix B gives the site rule.

**Table 13.** The provider’s live readings beside public real counts, one hour ahead. Real counts pool 15 datasets with equal weight: 13 count people passing a sensor and two measure people inside (a gym and a library), also shown alone. Each source’s MAE is on its own 0 to 100 scale, so compare within a column. The provider’s newest reading is the latest at any age; scored count rows have the required hourly lags. The provider-side carried-departure policy, added on 29 November, uses the preceding-hour reading and falls back to curve plus offset; Section 6.6 gives its matched comparison.

| Measure | Provider’s live readings | Real counts, 15 datasets | People inside: gym and library |
| --- | --- | --- | --- |
| Weekly curve as a forecast: slope, r | 0.50, 0.36 | 0.92, 0.79 | 0.76, 0.62 |
| Quiet hours, busy hours: observed minus curve | +11.5, −13.9 | +0.3, −1.4 | −0.5, −4.0 |
| Departure correlation at 1, 2, 3 hours | 0.74, 0.26, 0.16 | 0.74, 0.61, 0.54 | 0.83, 0.78, 0.73 |
| MAE: weekly curve | 26.40 (popular times) | 9.58 | 14.36 |
| MAE: newest reading as the forecast | 21.94 | 10.36 | 8.23 |
| MAE: curve + trailing offset | 24.55 | 7.75 | 7.85 |
| MAE: curve + latest departure | 19.22 (hour-old, else offset) | **6.41** | **6.29** |

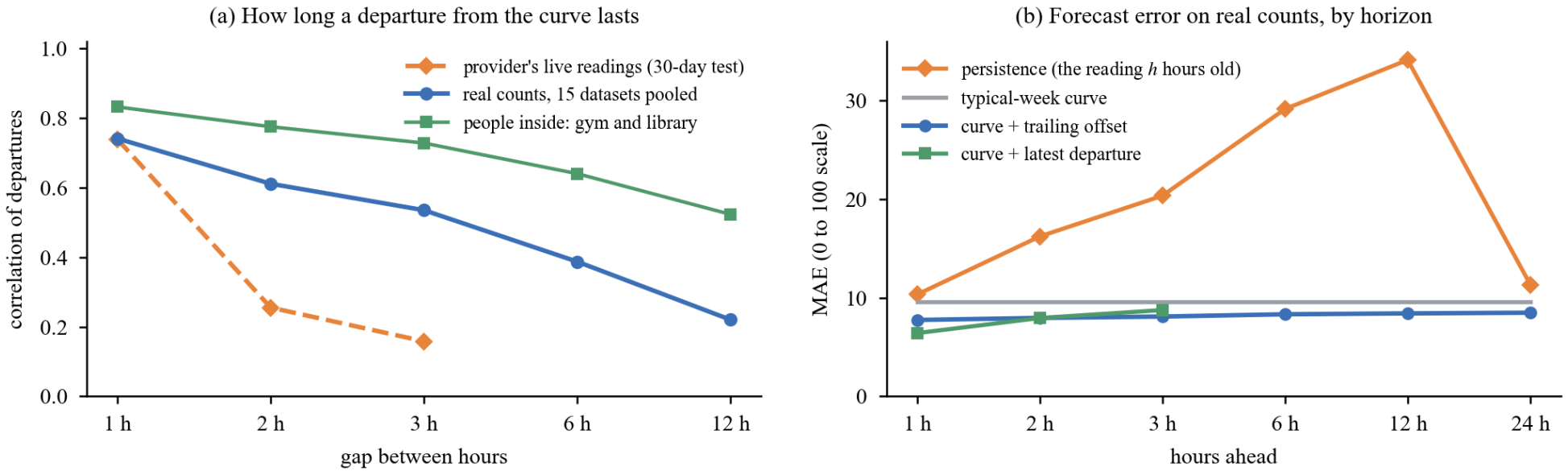

**Figure 12.** The provider’s live readings beside 15 real-count datasets. (a) How long a venue’s departure from its typical-week curve persists. (b) Forecast error on the real counts by how far ahead the forecast is made (pooled, active hours).

Part of the result carries over: the curve alone is never best. Adding the latest departure to the next hour’s curve gives the lowest one-hour error in 14 of the 15 datasets, 33% below the curve (MAE 6.41 against 9.58; registered without a pass rule), and the trailing offset beats the curve at every horizon to 24 hours.

The provider-specific findings do not carry over as stated. The way they fail points to the provider’s readings and curves; the tests also differ in what is counted, how curves are built and the labels’ lattice. Real counts follow their curve closely (slope 0.92, r 0.79), so the raw hour-old count loses to the curve in 9 of 15 datasets. Under the pass rules registered before any download, the first finding replicated in 4 datasets: the hour-old reading beat the curve with both 95% intervals, on error and on exact level, above zero. The calibration finding required 95% intervals placing slope below 0.8, r below 0.7, quiet-hour departures above zero and busy-hour departures below zero. The decay finding required the one-hour correlation interval above 0.5 and the three-hour to one-hour ratio interval below 0.5. Neither finding replicated in any dataset. A second registered claim, that rule (b) is the best simple predictor, replicated in none of the 15 either: at one hour the curve plus the offset beat the hour-old reading in 11 datasets, and in the other 4 neither was clearly ahead (pooled MAE 7.75 against 10.36). Real departures last longer (0.61 two hours on and 0.54 three, against the provider’s 0.26 and 0.16): the provider’s value swings around its curve more widely and, after the first hour (0.74 for both), returns to it much faster.

The gym and the library, which count people inside rather than passers-by, side with the provider on the first finding: the hour-old count beats the curve by a wide margin (exact level 66.0% against 48.1%, MAE 8.23 against 14.36), the curve fits worse (slope 0.76, r 0.62), departures persist longest (0.73 at three hours), and carrying the latest departure onto the curve is better still (MAE 6.29).

**Exploratory extensions.** Ten more checks ran after the registered analysis, outside its pass rules. (1) Six KIT libraries that close at night, missing the registered rule only because Seatfinder logs nothing while closed, scored at open hours (12,248 hours): the hour-old count beats the curve (MAE 8.13 against 15.32), departures persist (0.80 at three hours), and the latest departure on the curve is best (MAE 5.32). (2) Five rooms at the National University of Singapore (ROBOD): the hour-old count scores MAE 12.18 against 21.63 for a two-week curve on occupant counts, and 5.53 against 11.77 on Wi-Fi devices. (3) The 153 usable indoor Wi-Fi access points of the Universitat Politècnica de Catalunya’s Campus Nord, Barcelona (71,926 hours): the hour-old count beats the curve at 152 of 153, MAE 8.87 against 16.60. (4) To test whether the provider’s typical weeks follow real people, I set those of 695 New York venues beside hourly entries at the nearest subway station (34 stations with at least five venues within 400 m, March to May 2026). The rhythms match closely (median r 0.74; 0.81 citywide), and at 28 of 34 stations the venues match their own station better than others (mean gain in r 0.033, interval 0.017 to 0.050), so the curve carries each block’s own rhythm; station entries are not a venue’s crowd, so this checks rhythm rather than level. (5) to (10) Fourteen more open series through the registered engine: the latest departure on the curve was best at Zurich’s Cassiopeiasteg footbridge, the only one of five suggested counters passing the site rule (MAE 7.35 against the curve’s 11.77) and Hardbrücke tram stop (5.38 against 7.05), 17 Aarhus libraries (9.25 against 15.26), a Korean gym and pool (8.56 against 11.41), a university library’s late-night head counts (5.08 against 12.91), Wi-Fi devices in 12 Bologna libraries and museums (7.89 against 12.48), six Orléans venues (14.02 against 16.58), the St. Gallen and Geneva university libraries (5.05 and 3.91), York’s two city-centre footfall cameras (6.38 against 9.64), Toronto’s island ferry (7.23 against 20.50) and 167 counting lines of Wellington City Council’s transport sensors (10.00 against 11.13); it was level at a Japanese library (6.70 against 6.86) and worse at 12 Montpellier pools (17.32 against 15.65), whose departures barely persist (0.27 after an hour). The hour-old count alone beat the curve at the footbridge, the two university libraries and the ferry, and lost to it at the tram stop, whose commuter peaks the curve already predicts, at York and in Wellington. The St. Gallen, Geneva and Wellington data are used with permission.

# 7 Discussion and the November retrain

## 7.1 Interpretation

This section reads Sections 6.1 to 6.8 together. The November models it names are reported in full in Section 7.2.

**The latest reading.** Where an hour-old reading exists, using it at full weight is the best of the fixed rules tested on the provider's readings (Section 6.1); the curve plus the latest departure, best on public counts (Section 6.8), was scored on the same readings in Section 6.6: on the 57,900 with a reading from the hour before, repeating it missed by 9.99 points on average and adding its departure to the next hour's curve by 13.17. 2.8.0 took that reading as an input and on real readings used it less well than repeating it does (Section 7.2, Table 15); 3.0.0 serves with its reading inputs empty. Where none exists, about half of venue-hours in the 30-day window, rule (b) serves the corrected curve.

**On spring rows, the trees' gain holds in every held-out city.** On the gate slice the model's output correlates with the raw curve at 0.9638: the curve supplies the rhythm and most of the level, and the model a correction. Its spring MAE gain did not carry over to the later live readings (Section 7.3), so the gain is shown only on spring rows of unknown provenance.

**Recent readings provide the clearest gain.** The spring corpus holds about 25 realtime rows per venue across 168 weekly slots. On 2026-09-06, 9,339 rows across 1,228 venues carried provider-labelled live provenance, a median of six each. On these provider estimates, the latest reading contributes most within the next hourly slot; the experiments do not separately identify the effects of collection frequency and history length.

**Application.** The retrospective card matched the provider's level on 54.9% of scored venue-hours. No user study establishes whether this improves venue choices. Flock received only venue-level scores from the busyness provider, built from aggregated, anonymised signals; no individual's data reached Flock.

## 7.2 The November retrain: 96.2% benchmark accuracy and the label audit

**Starling 2.8.0 reached 96.2% accuracy on the November provider-data benchmark**: within 10 points of the provider's reading, over 712,165 held-out readings, against 86.9% for rule (b), and passed all eight gate tests on 26 November. It entered production that evening. A label audit prompted by an internal review on 27 November found strong evidence that the provider's returning feed, from 23 October, was generated from its own weekly forecast. The mechanism remains an inference from stored values; the provider was asked about it on 28 November. The 96.2% is the benchmark's result. It is not accuracy on independently observed crowds, and the paper does not claim it as such. Section 7.2.1 gives the registered test and its verdict, 7.2.2 the evidence about the readings, and 7.2.3 the tests on real readings that led to 3.0.0 and the quarantine; the rest of the November work on generated readings is reported only where a later section relies on it.

### 7.2.1 The registered test and its verdict

**The registered test.** The retrain learns the live features rehearsed in Section 6.7 and has 104 inputs against v2.6.0's 106: it takes five live-reading inputs instead of blending a reading in after the fact, gives live readings at least 80% of the training weight (92.0% as trained), drops the row-type flag and the twelve inputs that need a date the typical-week rows lack (the month and its two angles, four season flags, three daylight inputs and two temperature-anomaly inputs), and adds six sports-schedule features. It is the first test in this paper whose hypotheses, split rule and thresholds were fixed in code before its data existed, on 25 and 26 September 2026; its comparator, rule (b), production's rule from 13 October to 1 November, was chosen on 13 October, before every held-out date. The choices on cities, comparator, recipe, timing and the no-curve check were recorded on 2 November, the mix on 5 November, its reversal on 13 November, the final plan on 14 November, a second candidate on 18 November and a size rule on 25 November, all before the export, and a third candidate on 25 November, after the export and before its features were prepared. A full rehearsal on 5 November, holding out 23 October to 5 November, all of it generated readings, failed one test, H5 (–1.69 within 10, –3.21 to –0.18); the mix was chosen that day and reversed on 13 November. Three changes in the 25 September plan (training on absolute error, dropping Beijing's rows, dropping six more features) were left for ablations after the verdict; all three ran on 28 November, on the real readings of candidate R, introduced later in this section.

- **H4.** The retrain scores higher than rule (b) on within one level over the 14-day held-out window in the six cities, and its date-block 95% lower bound is above –1.0 point.
- **H5.** Its within-10 difference meets the same –1.0-point noninferiority bound.
- **H6.** It beats the weekly curve on within one level with a lower bound above zero, and its band MAE is no worse than the curve's.
- **Five guards.** At least 1,000 readings over at least 5 dates; neither the retrain nor production's model was fitted on the window; no city of the six with 300 or more readings falls more than 2 points behind rule (b) on within one level; within one level is not below the rule engine's; MAE is at most 1 point above rule (b)'s.
- **Analysis.** 2,000 date-block bootstrap resamples. The intervals are percentile intervals over the 14 date blocks. The constant-answer reference, the configuration tested in this paper, production as served (model mode since 1 November; its 23 November switches replayed off and on from 6 November) and the mix are recorded beside the verdict, each under its own label; none changes the decision.
- **Decision.** H4 to H6 and the five guards are the gate's eight tests. The retrain ships only if all eight hold; otherwise production keeps serving, and the result is reported either way. Before any ship, the retrain's category curves for venues with no curve of their own (Section 6.5) are scored out of sample on the window; they serve only if they beat the rule engine.

**The sample.** The window is 12 to 25 November, the 14 dates before the export, which ran on 25 November, four days early, when the provider's subscription (paid through 30 November) was cancelled at 11:08 EST and live collection ended (the export from 12:03 EST; newest reading 15:59 UTC). The gate scored 712,165 readings at 5,515 venues in the six cities read every hour (Chicago, Denver, Los Angeles, the Lehigh Valley, Philadelphia and Seattle); Miami, Tokyo and Barcelona were held out of training whole (435,407 rows). The registered candidate trained on 1,481,472 provider-labelled live readings through 11 November, 89.3% of them stored after 23 October, and 2,052,008 typical-week rows.

**The sample in detail.** The gate replays the serving path with the curves stored at the export, so the replay is not fully point-in-time, and it covers readings at hours whose smoothed curve is above zero; the model's answers at zero-curve hours are measured in Section 5.2. Every other city, chiefly the 24 fill cities read since 30 October, is scored beside the verdict, report only (515,749 held-out readings as scored). With no live readings after a ship, the 14-day forward check planned for the final refit, the registered plan's refit of a passing recipe on all the data, was dropped.

**What the window could detect.** Before the export I computed the smallest difference a 14-day window could detect at 80% power, and set H5’s bound strict on purpose: the rehearsal in Section 6.7 is the case it exists to stop. The window that ran held twelve times as many readings in the six cities as the calculation assumed, and the realised 95% interval on H5 is ±1.9 points.

**The size rule, and the size chosen.** On 25 November, before the export began, a size rule was fixed in outline: depths 8, 10 and 12, each grown to 5,000 trees at the registered settings, are scored at checkpoints on the trainer’s early-stopping split, which holds out whole training cities, and neither holdout is read. The setting with the lowest MAE on those cities’ live readings replaces 800 trees of depth 8 only if that MAE is at least 2% lower and the all-rows MAE no worse, taking the smallest setting within 0.5% of the best. The probe took depth 10 at 2,000 trees: on the seven held-out training cities’ 137,791 live readings with a curve, every one generated by the provider, its MAE was 4.6967, 2.03% below the registered size’s 4.7941. How size is counted and where the 2% bar applies were settled after the probe (Appendix A): applied to the best alone, the bar would let the rule take depth 10 at 1,600 trees; applied to the smallest near-tie alone, it would keep the registered size; and counting trees instead of learned values, the rule would take depth 12 at 800 trees. All three candidates and the final refit use depth 10 at 2,000 trees. The probe’s MAEs are errors against the same training-city readings and are not counted as forecasting accuracy.

**The verdict, on generated readings.** The registered candidate was trained on 26 November on the CPU (12 threads, a pinned seed, 2 hours 54 minutes over 31 cities) and gated that evening as 2.8.0-starling. It passed all eight tests (Table 14). H4: within one level 99.9% against rule (b)’s 99.3%, +0.62 points (95% date-block interval 0.55 to 0.70). H5: within 10, +9.31 (7.46 to 11.20). H6: +6.86 over the weekly curve within one level (5.36 to 8.65), with band MAE 0.162 against 0.520. Every guard held: each of the six cities gained 0.5 to 0.7 points within one level, the rule engine trails by 13.99 (13.38 to 14.61), MAE fell from 6.39 to 3.49, and production’s model had learned nothing after 18 August. Under the registered rule H4 to H6 are supported, on readings the provider had generated, so the support does not establish accuracy on real crowds. On the same generated readings: the exact level, which the gate does not test, rose from 71.8% to 83.9% (+12.11, 10.92 to 13.35). Fourteen date blocks are few, and percentile intervals over them run a little narrow: a jackknife t interval over the same dates, computed after the verdict, gives H5 +9.31 (7.07 to 11.55) and H4 +0.62 (0.54 to 0.71), and no test’s outcome changes. The intervals describe day-to-day variation inside this fortnight and say nothing of other months. With its 23 November switches off, production’s v2.6.0 scores 84.3% within 10, 69.5% exact and an MAE of 6.82. The retrain leads on each of the 14 dates (within 10 between 95.1% and 97.4%, against 81.2% to 92.5%) and in each city (94.1% in Los Angeles to 99.0% in the Lehigh Valley, against 86.1% to 87.9%). The 25 report-only cities, 515,749 readings, would pass every test too: within 10, 91.7% against 81.6%. One of them is Miami, held out as a city and by date (11,752 readings): 78.8% against 69.8% (its curves alone 45.4%). On the held-out cities’ own slice, the 39,752 Miami live readings since September, 9,912 of them real, the retrain’s MAE is 11.70 against the curve’s 18.43, three quarters of those readings generated; on the 9,912 real ones it is 25.2 against 28.4 (Table 15).

**Table 14.** The registered verdict of 26 November on the 712,165 model-served readings of 12 to 25 November 2026 in the six gate cities, every one of them, the evidence suggests, generated by the provider (Figure 13). The figures measure agreement with the provider’s labels; they do not establish accuracy on independently observed crowds. Neither the retrain nor production’s model was fitted on these readings. Bold marks the best value; bias is mean predicted minus observed. Production’s row is a replay outside the gate, and the row marked † was computed after the verdict.

| Configuration | Within one level ↑ | Exact level ↑ | Within 10 ↑ | Band MAE ↓ | MAE ↓ | Bias |
| --- | --- | --- | --- | --- | --- | --- |
| **Retrain 2.8.0-starling, as gated** | **99.9%** | 83.9% | 96.2% | 0.162 | 3.49 | +0.08 |
| The mix, a benchmark (the retrain with an hour-old reading, else curve + 0.85 × offset) | 99.8% | 83.2% | 94.8% | 0.170 | 3.78 | +0.16 |
| Rule (b), the registered comparator | 99.3% | 71.8% | 86.9% | 0.289 | 6.39 | −0.37 |
| Newest training reading for the venue, weekday and hour, else rule (b) † | 99.8% | **92.5%** | **96.9%** | **0.077** | **1.64** | −0.15 |
| Production to 13 Oct (Table 4, first row) | 99.3% | 71.9% | 87.1% | 0.289 | 6.37 | −0.51 |
| Production in November: v2.6.0, model mode, 23 November switches on | 99.2% | 71.2% | 86.6% | 0.296 | 6.46 | −0.15 |
| Weekly curve alone (popular times) | 93.0% | 55.2% | 61.5% | 0.520 | 11.48 | +10.00 |
| Rule engine | 85.9% | 39.2% | 35.2% | 0.757 | 17.54 | +6.55 |
| *Constant “Not Busy” (reference)* | *94.9%* | *29.1%* | *47.4%* | *0.760* | *15.58* | *−9.58* |

### 7.2.2 The label audit

**Evidence about the readings.** From the first post-outage answer, at 07:09 on the provider’s clock on 23 October, the stored values exhibit structure consistent with generation from the provider’s own weekly forecast. Their source was classified as live by the collector. The following evidence supports the generation inference; raw responses were not retained and the provider has not confirmed how the numbers were made. The plainest sign is the weekly repetition (Figure 13): a venue’s reading is the same number as its reading seven days earlier in 89% to 99% of pairs, and within 10 points in 98% to 100%, every week and in all 31 cities, where the real readings of September and early October were the same 14% to 18% of the time and within 10 points 36% to 44%. The audit treats all 2,593,093 of the 2,762,440 provider-labelled live readings from 23 October on as suspect (Section 4.2), including readings with no week-earlier match.

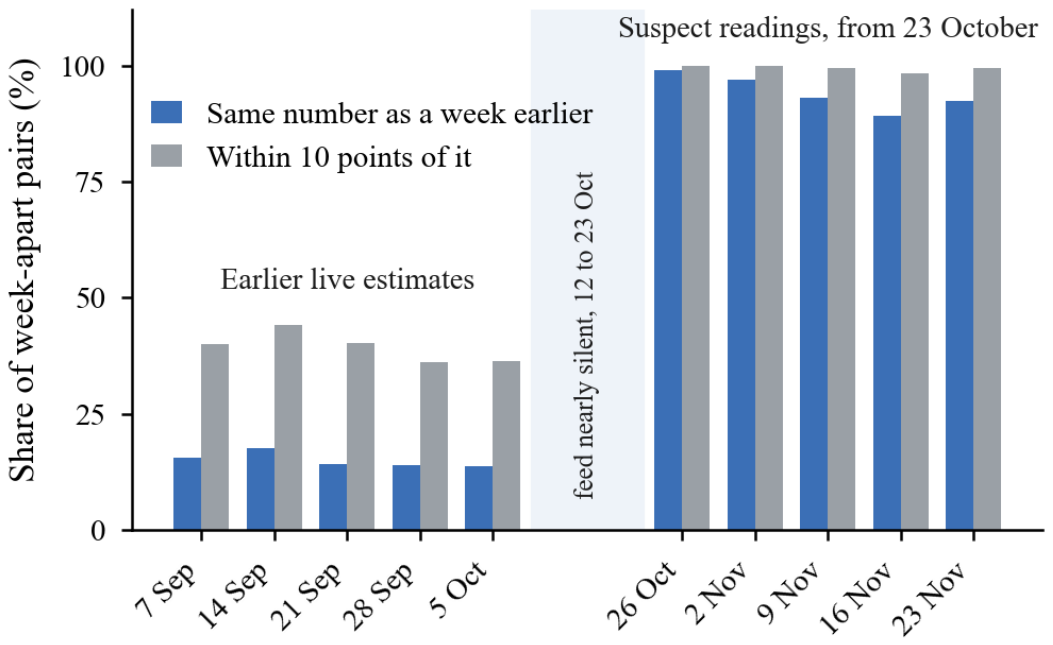

**Figure 13.** Each live reading against the same venue’s reading 168 hours earlier, by week (weeks start on Monday; the last runs to 25 November). The first five weeks hold earlier live estimates (2,528 to 26,586 pairs a week); from 26 October the weeks hold suspect readings, which the audit classifies as generated (38,243 to 545,328 pairs a week).

The first returning run already shows the change: its 256 Pennsylvania readings correlate 0.97 with the forecast returned beside them, where the same hour on three earlier Fridays correlated 0.25 to 0.41. The 806 venues read in both periods went from a median of 12.5% of week-apart pairs equal to 97.5%. The number follows that forecast. It is 0 wherever the forecast returned with it is 0 (38,215 readings; before the outage 80% of 5,991 readings at such a forecast were above 0), hardly ever near 100 (readings of 90 or more fell from 15.2% to 0.04%), and fixed per weekday and hour (94.9% of readings equal their slot's usual value, against 43.8% before), moving with the forecast when the provider re-issued it (correlation 0.91, against 0.001 before) and by shared, rule-like adjustments for weather, public holidays and events near the venue. A small boosted-tree model trained on other venues reproduces the number from the forecast and a few facts about the venue and the hour to within 5 points for 96.7% of test-window readings at venues it never saw; given the same inputs, it reaches 18.2% on the real readings.

The collector audit found no local replacement or rewriting of these values. My collector did not change between 28 September and 27 October, stores a value as live only when the provider's answer flags live data as available, and never caches, rewrites or re-serves a reading. Three exports taken on 8 October, 5 November and 25 November hold identical values for every reading they share (136,988 and 878,360 live rows), so nothing was rewritten later. Raw answers were never kept, so the flag is known from the collector's code alone. The provider had acknowledged a delivery problem on 17 October. I treated the returning rows as a restored feed without checking whether they were measurements. The provider's reasons are not known. Checks on columns the collector already stored would have caught it on the first day. In each of 563 hourly city cells before the outage the live value correlated at most 0.57 with the forecast beside it, and in each of 6,008 after it at least 0.75; every cell before held some reading above 0 where the forecast was 0, and none after. The checks in place counted rows and hours.

**What the verdict measures.** On the generated readings the models need no history of a venue to score this well: at the 1,414 venues first read during the window (16.1% of the test readings), 2.8.0 is within 10 points 96.0% of the time in a replay that withholds every reading of the venue and 99.3% with the feed, against 64.6% for the stored curve. A plain lookup beats the model: the venue's newest earlier stored reading for the same weekday and hour, with rule (b) where there is none, scores 97.3% against 2.8.0's 96.2% (Table 14's 96.9% uses training-period readings only). Of 2.8.0's hits within 10 points, 76.6% were readings equal to the venue's reading a week earlier; on the 0.75% (5,321) that moved more than 10 points it scores 63.5%. The test measured how well a model recomputes the provider's transform of its forecast, and how current Flock's stored curve was. On these readings the curve alone lands within 10 points 61.5% of the time (30.9% in the 30-day window), only 155 of the 712,165 are Packed (17.0% of real readings), and a constant “Not Busy” is within one level 94.9% of the time.

### 7.2.3 Real readings, and the model that serves

**On earlier live estimates.** 2.9.0-starling, the masked-copies model, is the retrain's recipe with its live training rows repeated with the newest reading hidden and again with every reading input empty, so that it could serve without a feed; it passed the same gate on the same generated readings (within 10 points 96.0%) and did not ship. Miami's real readings were excluded from fitting 2.8.0 and 2.9.0: Miami was held out of training and read at 11:00 and 19:00, so the models had its older readings and offsets but never a reading from the hour before. On Miami's 9,912 real readings 2.8.0 is within 10 points 27.0% of the time and within 15 points 38.3%, against 28.4% and 38.5% for the stored weekly curve; it misses by 25.2 points on average against 28.4 and names the exact level about 2 points more often (Table 15). The within-15 rate's 95% interval is 37.1 to 39.5. On the same Miami venues and hours after 23 October, on generated readings, the same model scores 73.4% within 10 points, though its own number for a slot barely changed between the two periods (mean difference 3.7 points, correlation 0.94): the jump is a change in what was scored. The readings and the stored curve lie on a 5-point grid and only 21% of the model's numbers do, which costs the model on a within-10 comparison: rounded to the grid, 2.8.0 is within 10 points 31.8% of the time in Miami, 3.4 points above the curve (date-block interval 2.4 to 4.4). The figures above replay serving with the offsets of Miami's older real readings, which production did not have; Table 15 also gives 2.8.0 with no reading input, as served briefly on 28 November before 3.0.0 replaced it. These Miami data have been reused for several model and serving decisions; they are out of fitting sample but no longer an untouched test. Where an hour-old real reading exists, repeating it is the best forecast measured: on the 82,571 Pennsylvania real readings with one, rule (b) is within 10 points 80.1% of the time, and 2.8.0 and 2.9.0, which trained on these very readings, reach 59.5% and 57.8%.

**Table 15.** November models on earlier live estimates. (a) Miami, 9,912 readings (5 September to 12 October, 591 venues, 38 dates, at 11:00 and 19:00), excluded from fitting these models; none has a reading from the preceding hour. † uses older real offsets that production no longer had. (b) A matched subset of 9,893 Miami readings at hours with a curve, with no reading input; the deployed model is RA, version 3.0.0. R and L were trained on 27 November, M and RA on 28 November. Real-only refers to the live labels: typical-week training rows remain in these recipes. These data have been reused for selection. (c) Philadelphia and the Lehigh Valley, 82,571 readings with a preceding-hour reading, in sample for 2.8.0 and 2.9.0. Bold marks the best value within each panel. Appendix B reports grid sensitivity for panel (b).

| Configuration | Within 10 ↑ | Within 15 ↑ | Exact level ↑ | MAE ↓ |
| --- | --- | --- | --- | --- |
| *(a) Miami, 9,912 readings; older real inputs* | | | | |
| Weekly curve alone (stored) | 28.4% | 38.5% | 26.4% | 28.4 |
| Curve + 0.85 × offset | **28.9%** | **39.6%** | **30.4%** | 26.0 |
| 2.8.0-starling, older real offsets † | 27.0% | 38.3% | 28.5% | **25.2** |
| 2.9.0-starling, older real offsets † | 26.7% | 38.0% | 28.4% | **25.2** |
| *(b) Miami, 9,893 matched readings; no reading input* | | | | |
| Weekly curve alone (stored) | **28.4%** | **38.5%** | 26.4% | 28.4 |
| 2.8.0-starling | 26.3% | 37.4% | 28.5% | 25.8 |
| RA (3.0.0-starling): R trained on absolute error | 27.6% | 38.1% | **28.8%** | **25.7** |
| R: 2.8.0's recipe on real readings only | 25.5% | 35.9% | 27.7% | 26.2 |
| L: R with the spring readings added | 18.9% | 28.6% | 22.8% | 29.4 |
| M: R with masked copies of its live rows | 24.9% | 35.5% | 26.7% | 26.3 |
| *(c) Pennsylvania, 82,571 readings; preceding-hour input* | | | | |
| Weekly curve alone (stored) | 29.6% | 40.0% | 29.6% | 27.1 |
| Rule (b), the reading repeated | **80.1%** | **82.7%** | **76.8%** | **10.1** |
| 2.8.0-starling (in sample) | 59.5% | 75.6% | 59.5% | 12.4 |
| 2.9.0-starling (in sample) | 57.8% | 74.5% | 58.6% | 12.5 |

**What to serve without a feed.** The feed had ended on 25 November and its readings since 23 October were suspect, so the tests that followed asked what to serve with no reading at all, each judged on real readings against a rule fixed before it ran. A study of 27 November compared nine no-feed candidates, from the stored curve and the venue's own median real reading for the weekday and hour to small boosted trees fitted on history; none beat the better of the curve and 2.8.0 by the margin its rule set (2 points of MAE and 3 of within 10). At 28 days (83,482 readings in Philadelphia and the Lehigh Valley) their MAEs ran from 25.15 to 26.85 points, against the curve's 26.64. 2.8.0 had trained on those readings, so the study is an exploratory retrospective comparison, and a planned leakage review did not run. With no feed, nothing I tried is much closer to real readings than the weekly curve. The category curves at hours whose curve is zero missed by 6.8 points less than the model but named the level 13.8 points less often, and failed their rule. The category curves themselves, which serve venues with no curve of their own, had beaten the rule engine out of sample before the ship, on generated readings (MAE 10.82 against 18.46); on 146,217 real readings of September and October, with each venue's own curve withheld, 3.0.0's table missed by 3.45 points less than the rule engine (95% interval 3.18 to 3.73) and named the exact level 8.1 points more often (7.4 to 9.2). Those readings include ones 2.8.0 trained on; on 9,215 Miami readings that no model trained on, 3.0.0's table lowered MAE by 7.19 points and raised exact-level agreement by 5.83 against the rule engine.

**Retraining on real readings.** Seventeen model candidates were then judged, each against the model serving at the time, on 9,893 real Miami readings that none of them trained on (Figure 14). R, 2.8.0's recipe with real readings as its only live labels, missed by 0.37 points more than 2.8.0 on average (95% interval 0.23 to 0.53); L, R with 385,845 spring readings added, by 3.61 more; M, R with masked copies of its live rows, by 0.56 more; and the averages and variants of them tried next all missed by more than 2.8.0 as well. R trained on 72,949 real readings through 28 September, fewer and earlier than 2.8.0's, so the label-source effect is confounded with training size and dates. The September plan had deferred three changes. One of them, RA, is R trained on absolute error instead of squared error, and it was the first candidate ahead of 2.8.0 on within 10 in every set: +1.29 points in Miami (95% interval 0.79 to 1.77), +0.90 on the 68,056 spring readings of the three held-out cities and +1.03 on R's check set (83,482 real readings of 29 September to 12 October in Philadelphia and the Lehigh Valley, where 2.8.0 trained), with bias falling from +1.8 to −0.4. Its MAE difference from 2.8.0 was −0.05 in Miami (−0.14 to 0.04), and its MAE was 0.10 points higher on the spring readings and 0.25 higher on the check set. The rule asked for a clearly lower mean error, so RA did not pass it, and no fresh real readings were available for the confirmation the rule asks of a passing candidate; I deployed it as 3.0.0-starling on 28 November by an explicit override, which the model's gate record states. Of five challengers to 3.0.0, only the mean of RA and 2.8.0 (EA1) passed its rule, lowering the average miss in Miami by 0.05 points (0.01 to 0.09) at a cost of about half a point of within 10; it came after more than a dozen comparisons on these readings, half of it is the model trained mostly on generated readings, and it would need two models served, so 3.0.0 stayed. Three more seeds of RA's recipe matched its average miss to within 0.03 points but landed within 10 in Miami 0.34 to 0.55 points less often, which suggests that about 0.4 points of RA's 1.29-point lead there is the luck of its seed. Miami has been reused for all of these comparisons, and the intervals are not adjusted for that.

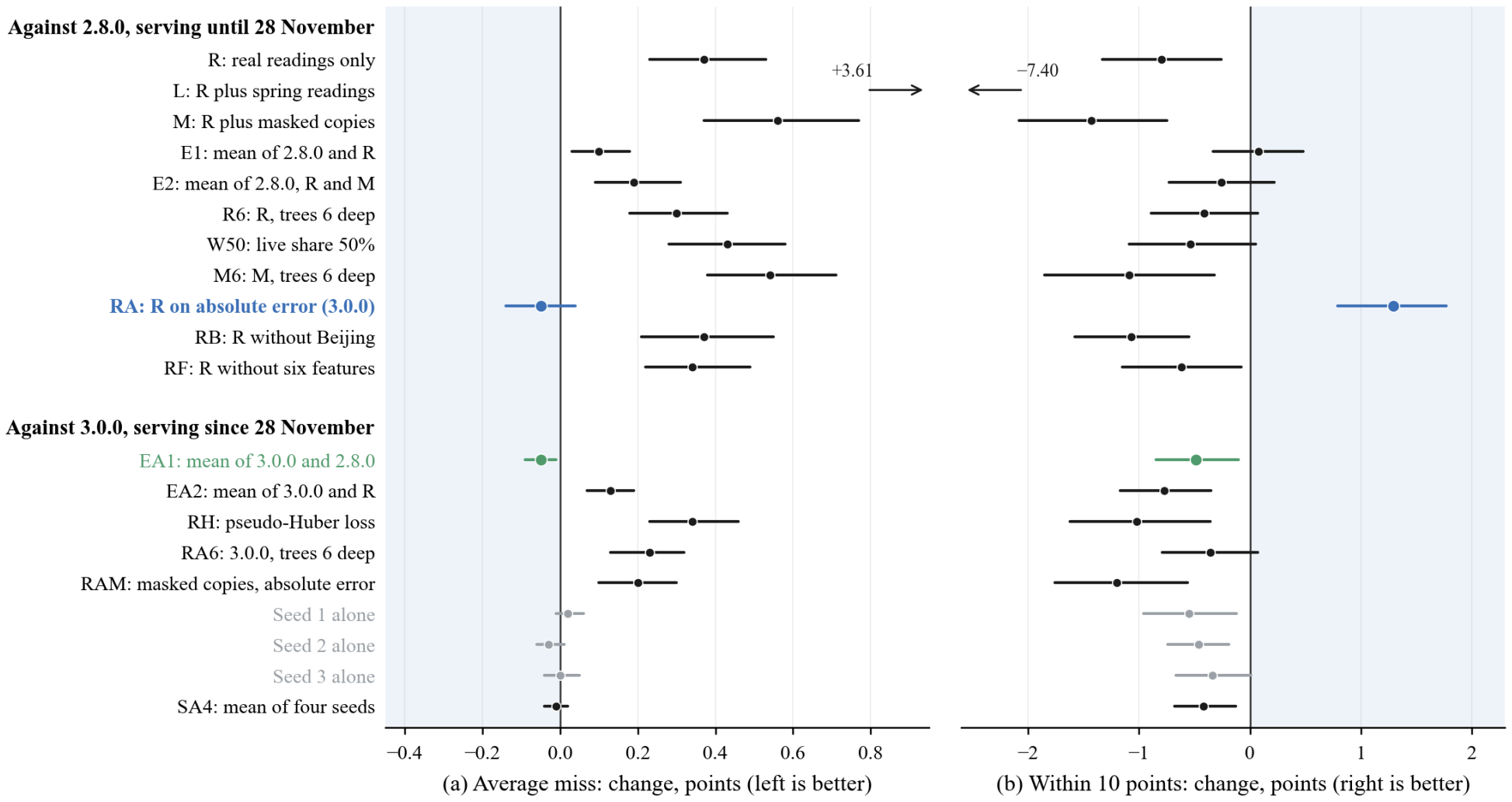

**Figure 14.** Seventeen model candidates and three individual seed runs from the comparisons of 27 and 28 November, each against the model it challenged on the same 9,893 real Miami readings (38 dates, 5 September to 12 October 2026), which no candidate trained on and which were reused for every comparison, served with no reading input. Dots are differences and bars 95% date-block intervals; the shaded side is better. (a) Average miss, in points. (b) Within 10 points, in percentage points. RA shipped as 3.0.0 (blue). EA1, the mean of RA and 2.8.0, met its rule and was not shipped (green). The three seeds are context, not candidates. L runs off the scale (+3.61 and −7.40).

**Quarantine and the current serving state.** Since 28 November the live readings of 23 October to 25 November, named in one file, are left out of serving, internal scoring, the exports and any new training: training refuses them unless an override for analysis is set, a feature file built under the old rules is refused at load, and a saved replay of the gate must carry a stamp naming the version of the quarantine it was built under. The model 2.8.0 itself was trained on the generated readings; the quarantine keeps them from its inputs and from any later training, not from what it already learned. Training also refuses a week in which at least half the readings equal the same venue's reading a week earlier: on the November export that check alone flags every week from 26 October (89% to 99%), while no real week reaches 18% (20.2% with the spring readings admitted). The check needs 500 or more week-apart pairs at hours whose curve is above 0; it separates these two kinds of label and is not a general test of where a label came from. All reading-based inputs are now empty.

**What serves, and what did not ship.** Production served 2.8.0-starling from the evening of 26 November and has served 3.0.0-starling, the candidate RA above, since 28 November. The masked-copies model 2.9.0 did not ship: on real readings it is no better than 2.8.0 (Table 15), and its refit, 2.9.1, has every real reading in its training data, so nothing is left to test it on. On 28 November the confidence changed from 37 under no-input 2.8.0 to 38 when 3.0.0 replaced it, using each model's within-15 rate on the matched Miami rows (37.4% and 38.1%, Table 15), a reference rate from one city at two clock hours that zero-curve and category-fallback outputs do not carry. On 27 November it had gone from the model's own 93, measured on training readings of which 89.3% were generated, to 38, the within-15 rate measured with offsets from older real readings, which production did not have; 37 is the same rate with no reading input.

### 7.3 Limitations

- **Relative readings, not headcounts.** This paper's labels are the provider's relative readings on a per-venue 0 to 100 scale, estimates from its own system. The forecast therefore predicts the provider's next live value, and a score of 70 means different crowds at different venues. The post-23 October values are classified as suspect and excluded from crowd-forecast validation (Section 7.2). No count inside a venue has checked these readings; the provider's typical weeks track subway entries beside 695 New York venues (median r 0.74, Section 6.8). On 15 public real-count datasets the provider-specific findings do not hold as stated, so they describe the provider's estimates rather than crowds in general. But 13 of those datasets count people passing a sensor; the two registered occupancy datasets and the KIT, Singapore and Barcelona series added later side with the provider: the hour-old reading beats the curve (Section 6.8).

- **The test window.** The September correction's accuracy rests on 119,939 readings over 30 dates in Philadelphia, the Lehigh Valley and Miami, three of the 34 cities in one season; the nowcast's gain comes from the two Pennsylvania regions alone. The online correction shipped on a three-day test, short of the five dates the band gate requires; the later 30-day replay supports the correction against the curve, subject to the snapshot limitation. Rule (b) was identified on this window (Section 6.1); the November tests that scored it on later dates used generated readings (Section 7.2). When the September correction said *Packed* it was right far more often than its predecessor (67.4% against 28.0%), but caught fewer Packed hours (45.3% against 49.2%, on 20,445 readings). Table 4's comparators include no fitted time-series model, such as exponential smoothing or a seasonal ARIMA, and no graph model of the BysGNN kind [7]; on real readings, the no-feed study of Section 7.2.3 scored each venue's median for the weekday and hour, and the latest-value lookup that Section 8 recommends was scored only on the November provider labels (Section 7.2.2).
- **The delta model's data and holdout.** Section 6.2 rests on spring rows of unknown provenance, and its three held-out cities are also the validation set. On provider-labelled live readings the spring-trained model loses to the curve: MAE 30.94 as served (display map on) against 26.40 for popular times over the 30-day test, and 27.52 against the curve's 26.42 for the model without the display map or offset, on 7,920 readings in the 8 September export. Production served it from 1 November until the retrain replaced it, as Section 5.2 describes, with the display map to 10 November and two switches from 23 November. Ten of its 106 features are never used (Section 5.1), and latitude, dropped as a feature, re-enters through daylight hours. Table 12's learner comparison is untuned and confined to three cities.
- **The November readings and the serving model.** Every reading stored after 23 October appears to have been generated by the provider, so the November verdicts and replays may measure agreement with those numbers; they are reported as provider-data benchmark scores, without independent validation against real crowd counts (Section 7.2). The previous model, 2.8.0, learned mostly from them (89.3% of its live training readings); its only out-of-sample real readings are Miami's 9,912, read twice a day with no hour-old reading, and real readings cover three cities in one autumn. The 23 November switches and the retrain's category curves were adopted on generated readings; all but the month average were later checked on real ones. The later checks support the category curves and, on the level only, the zero-curve rule: at hours whose curve is zero the model names the level more often than the rule engine but misses by more on average. The month-average switch, which only v2.6.0 used, was never checked on real readings. With no later readings no version can be scored forward, and the retained main real-reading sample ends on 12 October.
- **A silent feed.** From 12 to 23 October the provider returned almost no live readings, and from 23 October generated ones. Over 28 replayed outage start dates, losing the hour-old reading costs 20.7 points of exact level at once, then about 0.4 points a week for three weeks; an offset kept for a month would still beat the bare curve by 3.6 points, but each reading expires after 28 days, and rule (b) then falls back to the curve. Until a fix deployed on 15 October, the serving path also dropped offsets whose stored row was over seven days old. From 23 October the offsets and the nowcast served were built from generated readings, which have been quarantined since 28 November (Section 7.2).
- **The current model and reused evaluation data.** Version 3.0.0 shipped by an explicit gate exception on 28 November, chosen on Miami readings reused for more than a dozen candidate comparisons, with intervals not adjusted for selection; Section 8 gives its figures (its within-15 rate's 95% date-block interval is 37.0 to 39.2). No later real readings validate the deployed model prospectively.

### 7.4 What the evidence does not cover

The forecast predicts busyness normalised per venue, with 100 the busiest that venue gets (Section 4.1). So this paper does not show how many people a score means at a venue, or whether the five crowd levels match what a group sees at the door. That would take counts of people, the kind Flux, Flock's venue sensor, is built to make (its people counter is the subject of the companion paper [17]), and no such counts were collected in a venue with a curve. The served number's strength is the latest reading, whose value sits in the first hour (Sections 3.2 and 6.3, Figure 9), and the provider's real readings stopped on 12 October (Section 7.2), so the current model uses the weekly curve and its non-reading features, including calendar, weather, event, venue, category and neighbour information. The live-input defaults are departure 0, age 99 hours, offset 0 and offset count 0; the previous-hour curve remains available. On the independently collected counts and occupancy estimates, Section 6.8's replication favours adding the latest departure from the usual pattern to the next hour's curve.

## 8 Conclusion

**Starling 2.8.0 reached 96.2% accuracy on the November provider-data benchmark** (within 10 points of the provider's reading, over 712,165 held-out readings), against 86.9% for rule (b), and passed all eight gate tests; the label audit found strong evidence that those labels were generated from the provider's own forecast, so the score measures agreement with the provider's labels, not accuracy on observed crowds (Section 7.2). Starling's gradient-boosted trees also improved on the weekly pattern where they never trained: on the spring rows of three held-out cities the delta model cut the curve's MAE by 6.5% (2.06 points, 95% interval 1.44 to 2.75) and raised $R^2$ from −0.075 to +0.040, gaining in each city on MAE and on the five-level scale (Section 6.2). Those cities are also its validation set, and the gain did not carry over to the later live readings (Section 7.3). Version 3.0.0, which serves now, trained on typical weeks and real live readings and shipped by an explicit override of its gate rule, misses Miami's 9,893 real readings by 25.7 points on average against the curve's 28.4 and names the exact level more often, 28.8% against 26.4%, while it lands within 10 and 15 points about as often as the curve (27.6% and 38.1%, against 28.4% and 38.5%). These Miami readings were reused to choose it, so they support a descriptive comparison, and no later real readings provide a prospective test (Section 7.2.3).

For live readings the answer to Section 1.2's question is narrower: the largest gain over popular times came from the venue's own latest reading, applied by a fixed correction rather than by the trees. In a retrospective replay using the 8 October curve snapshot, the September correction named the exact level on 54.9% of 119,939 readings, within one level on 78.4% and within 10 points on 55.2%; the preceding model reached 30.8%, 58.3% and 26.9%. MAE was 31.8% below popular times. With a reading from the preceding hourly slot, exact-level agreement reached 77.0%. From two to 24 hourly slots ahead, the corrected curve retained an exact-level lead of about 3 points. On 15 public datasets, carrying the latest departure onto the curve gave the lowest one-hour error in 14, a predictor registered without a pass rule; rule (b)'s claim to be the best simple predictor replicated in none. The additional provider-data comparison in Section 6.6 favours persistence over carrying the departure, suggesting that the best arithmetic depends on the labels and their dynamics.

Lessons for other systems built on typical-week curves:

- before trusting a held-out test, check the labels for structure a lookup can exploit: here a reading's correlation with the forecast stored beside it would have flagged the change on its first day;

- make a same-slot lookup, the venue's own earlier value for the weekday and hour, a comparator beside the curve and the latest observation [8];
- give the trees the hour-old reading and hold them to repeating it: on 82,571 Pennsylvania real readings, repeating it was within 10 points 80.1% of the time, against 59.5% for 2.8.0, which trained on them;
- where labels come in steps (here multiples of 5), read within-$k$ rates beside the share of predictions on a step (Section 3.3).

**Competing interests.** The author founded Flock Social LLC, which builds the Flock app and the crowd forecast this paper evaluates.

**Data and code availability.** The provider's readings and typical weeks are used under its commercial terms and are not redistributed. The public counts of Section 6.8 are available from their publishers, some only with permission, as the credits state. The reproducibility archive described in Appendix B holds the declared plans and their hashes, the analysis scripts, the aggregate results and the sources' checksums; it contains no commercial readings, raw counts or trained model weights, and has no public download location yet.

## Acknowledgements

I am grateful to the KIT Library of the Karlsruhe Institute of Technology, the University of St. Gallen Library and the University of Geneva Library, which let me use their Seatfinder occupancy data, and to Wellington City Council, which let me use its sensor counts for this research; and to every city, council and researcher named below who publishes counts openly, on whose data the replication of Section 6.8 rests.

Data sources. The public counts of Section 6.8 come from Brisbane City Council; the City of Melbourne Pedestrian Counting System; Dublin City Council and the National Transport Authority; Cork City Council; Dún Laoghaire-Rathdown County Council (via Smart Dublin); Leeds City Council (Data Mill North) and the City of York Council (York Open Data), both containing public sector information licensed under the Open Government Licence v3.0; the City of Toronto (contains information licensed under the Open Government Licence – Toronto); Heart of the City, Auckland; Wellington City Council (transport sensors, VivaCity countlines, used with the Council's permission for non-commercial research); Kanton Basel-Stadt; Stadt Zürich (Open Data Zürich: the Bahnhofstrasse counts, measured by hystreet.com, and, under CC0, the Tiefbauamt's pedestrian counters and the Verkehrsbetriebe Zürich counts at Hardbrücke); the Cambridge Water Department; the Seattle Department of Transportation; the Metropolitan Transportation Authority (data.ny.gov); Crowdedness at the Campus Gym by Nick Rose (Kaggle, ODbL v1.0); and the KIT Library, Karlsruhe Institute of Technology, the University of St. Gallen Library and the University of Geneva Library, whose Seatfinder occupancy data are used with their permission. The open series of the sixth check come from Aarhus Kommune (opendata.dk, CC BY 4.0); Boryeong City (data.go.kr 15134612; no use restrictions); the University of Alberta Library (Borealis, doi:10.5683/SP3/TCY5XY, CC0); Saga City (BODIK, CC BY 4.0); Orléans Métropole (data.orleans-metropole.fr, Licence Ouverte v2.0, data of 15 October 2026); Montpellier Méditerranée Métropole (data.montpellier3m.fr, ODbL); and the Comune di Bologna (BolognaWifi Affollamento, CC BY 4.0). The room data come from ROBOD (Tekler, Ono, Peng, Zhan, Lasternas and Chong, National University of Singapore; figshare, CC BY 4.0). The campus Wi-Fi data come from Universitat Politècnica de Catalunya, Space and Time User Distribution in a University Campus (Mendeley Data, CC BY 4.0). Venue busyness readings came from a commercial venue-busyness provider, which has no part in and does not endorse this work. Weather data comes from OpenWeather (https://openweathermap.org/) under the Open Database License (ODbL). Sports schedules come from TheSportsDB and event listings from Ticketmaster. No dataset named here is released with this paper.

Every number behind Section 6.8 is kept in Flock's research database, with the 9,053,604 hourly public counts and each source's licence and required attribution.

Reproduction materials. The reproducibility archive, Flock-Forecast-Reproducibility.zip, contains analysis plans, hashes, scripts, source descriptions and aggregate results, without raw readings or counts. Appendix B states its access and reproduction limits. The provider-label audit supports an inference of generation; the provider has not confirmed its mechanism.

AI use. AI was used to debug, write and assist with the coding in this project.

## Appendix A: Choices made after seeing data

H1 to H3 followed Section 3's findings and several Section 6 analyses. Section 7.2 is the first test with rules fixed in advance, though its comparator was chosen on 13 October, its six-city verdict on 2 November and a rehearsal mix on 5 November (dropped 13 November), all before the export.

**Collection and candidate selection.** Bangkok's harvest gate was chosen after its refusal, Delhi's was run again after its refusal once venue searches had added 72 reference venues, and the cache's week-alignment check after the planned peak-hour check flagged 43 cache cities in a dry run; kept, that check would have left 261,132 venues and 43,865,808 rows (Section 4.2). After a size probe on held-out training cities' generated readings and before any candidate was trained, I counted a setting's size as trees $\times\ (3 \times 2^{\text{depth}} - 2)$ and required the setting taken, the smallest within 0.5% of the best MAE, itself to cut MAE by at least 2% against the registered 800 trees of depth 8; read otherwise, the rule would take 1,600 trees of depth 10 or 800 of depth 12, or keep the registered size (Section 7.2). The third candidate's rule was fixed after the export, before its features were prepared (Section 4.2). After the features and before any candidate was scored, the harvest-inclusive and third candidates were moved to a graphics card, with a twin of the registered candidate trained there for the comparison between them; the gate's replay was given more memory and each candidate's own export, with no setting changed; and the third candidate was left unscored after the PC stopped during its fit.

**Replays and deployment decisions.** On the November window, the breakdowns of the verdict by reading and level, the stored-reading lookup and every later replay of the gate were done after the verdict, on the same 14 days: the replays without the feed (which hide readings newer than a set age), the two models without live inputs, the kept offset, the zero-curve hours and production’s own row in Table 14; four more fitted models and 27 replays of the window in all, 21 of them before the masked-copies model was gated. The breakdowns and the lookup were not declared in advance; each replay was declared before its own results were read and after the one before it had been read: the first model without live inputs lost by 7.0 points within 10 across the 31 cities, on generated readings and its declared reading was that the recipe stood; a second variant, declared after that result, reversed it. One of these looks decided a serving choice for 2.8.0 at its ship: the model answers hours whose curve is zero, as v2.6.0 had since 23 November (Section 5.2). The masked-copies model passed after its recipe was chosen on the same days, which is not a second independent test of H4 to H6, and it did not ship. Its allowance, to give up at most 0.3 points of within 10 to the retrain with the feed, was written before the first masked-copies fit for the replay of all 31 cities with readings in the window and applied to the gate’s six cities after that fit had given up 0.25 there. The gated fit reproduced that fit’s numbers on every reading, so its pass was known before the gate ran; it was fitted on a graphics card, though the plan declared for it named a CPU fit. Its refit, 2.9.1, folds every held-out row into training, so nothing remains to test it on; the plan registered that refit for the registered recipe, and refitting the masked-copies recipe was my choice after the verdict.

**The label audit and real-reading comparisons.** The finding about the readings came after both verdicts, from an internal review no plan had declared; the label investigation that followed, Table 15 and the study of 27 November, declared before it ran, drew on the real readings of September and October. The checks of the serving choices on those readings, which kept them, were not declared in advance; the tests that followed were each declared before its own scores were read and after the study’s (Section 7.2).

**Earlier analyses and the replication.** Section 3.2’s measurements (1 to 8 September) overlap the three test days and informed the nowcast (weights fitted on 1 to 5 September). Section 6.1’s 30-day window was scored after the three-day result was known. The display map, offset weight and original nowcast weights were chosen on earlier rows; the serving clamp and one-point push were fitted on the first 30% of the held-out cities’ dates, inside the gate slice, and those cities gated every version from v2.2 on (Section 6.2). The two serving switches of 23 November were chosen and scored on rehearsal-export weeks an earlier audit had read, on readings the provider had generated (Section 5.2). Of the “no event nearby” rows (56.1% of the corpus), 59.5% were defaults correlated with city, so Section 6.5 disables the events lookup for both arms. The persistence baselines, two-way bootstrap, age-mix standardisation, changed-value readings and test-window stickiness were computed on 13 October, after this paper’s first version; rule (b), identified on the 30-day window, is scored on later dates in Section 7.2, which held generated readings only. The replication’s curve-plus-latest-departure predictor had no pass rule. Its provider-data comparison was added during the 29 November revision, after the original results and the replication were known, using the same 8 October snapshot; it is exploratory (Section 6.6 and Appendix B).

**Repeated selection.** The real-only candidate and seed comparisons reused Miami repeatedly, and 3.0.0 was deployed by an explicit override rather than a declared gate pass.

# Appendix B: Replication details and the reproduction archive

**Registered replication population.** A site needed a positive training-period 99th-percentile count, at least 1,344 observed training hours and at least 80% observed hours in its scoring window. The eight-week curve requires at least four observed same-weekday/hour values. F1 scores active target hours (curve at least 10) with an observed target and all three preceding hourly readings; the same rows are used for all predictors at horizons 1 to 3. All predictors are clipped to 0 to 100; point errors use unrounded predictions, while level assignment rounds half up. The provider replay, by contrast, rounds each serving step.

Data-handling rules (suppressed Brisbane counts, long zero runs in pedestrian series, repeated daylight-saving hours, Melbourne 2019’s source and the KIT seat estimates) are in the archive’s per-dataset report; setting Brisbane’s suppressed counts to 0 or 24, or dropping them, changes no registered Brisbane verdict.

**Table 16.** The 15 registered replication datasets. Scored hours are the active F1 population; 5,321,507 records include training spans and scoring windows, whereas these rows total 1,787,058 scored hours. Sites are dataset-site series, with Melbourne’s two periods counted separately.

| Dataset | Sites | Training span | Scoring window | Scored hours |
| --- | --- | --- | --- | --- |
| Brisbane | 15 | 2024-10-14 to 2025-10-13 | 2025-10-14 to 2026-10-13 | 80,737 |
| Melbourne 2019 | 48 | 2018-01-01 to 2018-12-31 | 2019-01-01 to 2019-12-31 | 265,730 |
| Melbourne 2025-26 | 90 | 2024-10-14 to 2025-10-12 | 2025-10-13 to 2026-10-12 | 502,862 |
| Dublin 2025 | 17 | 2024-01-01 to 2024-12-31 | 2025-01-01 to 2025-12-31 | 96,725 |
| Campus gym | 1 | 2015-08-14 to 2016-03-18 | 2016-03-19 to 2017-03-18 | 4,764 |
| NYC subway | 61 | 2024-10-01 to 2025-09-30 | 2025-10-01 to 2026-09-30 | 371,427 |
| Auckland | 21 | 2024-10-01 to 2025-09-30 | 2025-10-01 to 2026-09-30 | 132,900 |
| Leeds | 8 | 2024-07-08 to 2025-07-05 | 2025-07-06 to 2026-07-05 | 42,823 |
| Zurich Bahnhofstrasse | 4 | 2024-10-14 to 2025-10-13 | 2025-10-14 to 2026-10-13 | 20,258 |
| Basel | 21 | 2024-10-11 to 2025-10-10 | 2025-10-11 to 2026-10-10 | 118,462 |
| Cork | 11 | 2024-07-29 to 2025-07-28 | 2025-07-29 to 2026-07-28 | 63,462 |
| Dun Laoghaire-Rathdown | 4 | 2024-02-02 to 2025-01-31 | 2025-02-01 to 2026-01-31 | 17,155 |
| Fresh Pond (Cambridge MA) | 6 | 2023-01-02 to 2024-01-01 | 2024-01-02 to 2024-12-31 | 27,962 |
| Seattle trails | 2 | 2024-09-01 to 2025-08-31 | 2025-09-01 to 2026-08-31 | 9,871 |
| KIT Library seats | 6 | 2024-10-14 to 2025-10-13 | 2025-10-14 to 2026-10-13 | 31,920 |

**Intervals and registered outcomes.** Count-data intervals use 2,000 ISO-week-block bootstrap draws with seed 20261014. Sites within a dataset share the sampled weeks; datasets are resampled separately, then averaged with equal dataset weight. F1 replicated in 4 datasets, reversed in 9 and was mixed in 2. F1b, that rule (b) is the best simple predictor, replicated in none. F2 and F3 replicated in none. Added exploratory series are separate from these 15 registered datasets.

**Matched Miami grid sensitivity.** They use the same 9,893 rows for every predictor, from saved per-reading outputs. Projection means nearest multiple of 5, half up, clipped to 0 to 100; it is a sensitivity check, not the output served. The raw and projected within-10 rates differ enough to reverse comparisons with the weekly curve. MAE and the served rates remain the primary descriptions of the deployed arithmetic.

**Table 17.** Grid sensitivity on the matched no-reading Miami population of Table 15(b). Percentages use identical denominators; the projection is exploratory.

| Predictor | On-grid | Served within 10 | Projected within 10 | Served MAE |
| --- | --- | --- | --- | --- |
| Weekly curve | 100.0% | 28.4% | 28.4% | 28.40 |
| 2.8.0, no reading input | 19.7% | 26.3% | 31.0% | 25.78 |
| RA (3.0.0), no reading input | 20.3% | 27.6% | 31.9% | 25.73 |

**Availability and limits.** The archive, Flock-Forecast-Reproducibility.zip, also holds the deviations, per-dataset results and the 29 November revision checks. The provider is unnamed and its original responses were not retained, which limits independent verification of the provider-specific results.